\documentclass[10pt,twocolumn,letterpaper]{article}
\usepackage[T1]{fontenc}
\usepackage{times}
\usepackage{xspace}
\usepackage[dvipsnames]{xcolor}
\usepackage{graphicx}
\usepackage{amsmath,amssymb}
\usepackage{booktabs}
\usepackage[numbers,sort&compress]{natbib}
\usepackage[hyphens]{url}
\usepackage[format=plain,labelformat=simple,labelsep=period,font=small,compatibility=false]{caption}
\usepackage[font=footnotesize,skip=3pt,subrefformat=parens]{subcaption}
\usepackage[shortlabels,inline]{enumitem}
\setlist[itemize]{noitemsep,leftmargin=*,topsep=0em}
\setlist[enumerate]{noitemsep,leftmargin=*,topsep=0em}
\usepackage[letterpaper,margin=1in,columnsep=0.25in]{geometry}
\makeatletter
\def\manuscriptsection{\@startsection{section}{1}{\z@}%
  {-10pt plus -2pt minus -2pt}{7pt}{\normalfont\large\bfseries}}
\def\manuscriptssect#1{\manuscriptsection*{#1}}
\def\manuscriptsect#1{\manuscriptsection{\texorpdfstring{\hskip -1em.~}{}#1}}
\renewcommand{\section}{\@ifstar\manuscriptssect\manuscriptsect}
\def\manuscriptsubsection{\@startsection{subsection}{2}{\z@}%
  {-8pt plus -2pt minus -2pt}{5pt}{\normalfont\fontsize{11}{12}\selectfont\bfseries}}
\def\manuscriptssubsect#1{\manuscriptsubsection*{#1}}
\def\manuscriptsubsect#1{\manuscriptsubsection{\texorpdfstring{\hskip -1em.~}{}#1}}
\renewcommand{\subsection}{\@ifstar\manuscriptssubsect\manuscriptsubsect}
\def\manuscriptsubsubsection{\@startsection{subsubsection}{3}{\z@}%
  {-6pt plus -2pt minus -2pt}{3pt}{\normalfont\normalsize\bfseries}}
\def\manuscriptssubsubsect#1{\manuscriptsubsubsection*{#1}}
\def\manuscriptsubsubsect#1{\manuscriptsubsubsection{\texorpdfstring{\hskip -1em.~}{}#1}}
\renewcommand{\subsubsection}{\@ifstar\manuscriptssubsubsect\manuscriptsubsubsect}
\makeatother
\date{}
\usepackage{multirow}
\usepackage{algorithm}
\usepackage{algorithmic}
\usepackage{fvextra}
\IfFileExists{latexml.sty}{\usepackage{latexml}}{\newif\iflatexml}
\iflatexml\else
\usepackage[breakable,skins]{tcolorbox}
\fi
\usepackage{listings}
\usepackage{needspace}
\usepackage{microtype}
\usepackage{pifont}
\newcommand{\cmark}{\ding{51}}
\newcommand{\xmark}{\ding{55}}
\definecolor{manuscriptblue}{rgb}{0.21,0.49,0.74}
\usepackage[pagebackref,breaklinks,colorlinks,allcolors=manuscriptblue]{hyperref}
\usepackage[capitalize]{cleveref}
\crefname{section}{Sec.}{Secs.}
\Crefname{section}{Section}{Sections}
\Crefname{table}{Table}{Tables}
\crefname{table}{Tab.}{Tabs.}
\newcommand{\method}{TriLoupe\xspace}

\newcommand{\papertitle}{TriLoupe: A Self-Evolving Multimodal Reasoning Agent for Hierarchical Taxonomic Identification and Discovery}
\title{\papertitle}
\iflatexml
\author{Jiawei Wang \and Shenghao Wang \and Zexin Huang \and Peijie Ye \and Chuanqi Wang \and Qiwei Ma \and Quanlin Chen \and Zheqi Lv \and Xueqi Li \and Da Cao \and Tat-Seng Chua}
\newcommand{\paperfront}[1]{%
\maketitle
{\small\raggedright
National University of Singapore (J. Wang, T.-S. Chua)\par
Hunan University (S. Wang, P. Ye, Q. Ma, D. Cao)\par
Shenzhen University (Z. Huang, C. Wang, X. Li)\par
Sun Yat-sen University (Q. Chen)\par
Cornell University (Z. Lv)\par
Corresponding author: Da Cao.\par}
\par\noindent\textbf{Abstract}\par
#1\par
\noindent{\sffamily\small\bfseries Website:} \url{https://jiaweiwang-ai.github.io/Triloupe}
}
\else
\author{Jiawei Wang\textsuperscript{1}, Shenghao Wang\textsuperscript{2}, Zexin Huang\textsuperscript{3}, Peijie Ye\textsuperscript{2}, Chuanqi Wang\textsuperscript{3}, Qiwei Ma\textsuperscript{2}, Quanlin Chen\textsuperscript{4}, Zheqi Lv\textsuperscript{5}, Xueqi Li\textsuperscript{3}, Da Cao\textsuperscript{2,*}, Tat-Seng Chua\textsuperscript{1}}
\newcommand{\paperfront}[1]{%
\twocolumn[{%
\begin{tcolorbox}[width=\textwidth,colback=blue!2!gray!9!white,
  boxrule=0pt,frame hidden,arc=7pt,left=13pt,right=13pt,top=9pt,bottom=9pt,
  before skip=0pt,after skip=0pt]
{\raggedright\sffamily\Large\bfseries\papertitle\par}
\vspace{4pt}
{\raggedright\sffamily\small\bfseries
\mbox{Jiawei Wang\textsuperscript{1}}, \mbox{Shenghao Wang\textsuperscript{2}}, \mbox{Zexin Huang\textsuperscript{3}}, \mbox{Peijie Ye\textsuperscript{2}}, \mbox{Chuanqi Wang\textsuperscript{3}}, \mbox{Qiwei Ma\textsuperscript{2}}, \mbox{Quanlin Chen\textsuperscript{4}}, \mbox{Zheqi Lv\textsuperscript{5}}, \mbox{Xueqi Li\textsuperscript{3}}, \mbox{Da Cao\textsuperscript{2,*}}, \mbox{Tat-Seng Chua\textsuperscript{1}}\par}
\vspace{6pt}
{\raggedright\small
\mbox{\textsuperscript{1}National University of Singapore}\quad \mbox{\textsuperscript{2}Hunan University}\quad \mbox{\textsuperscript{3}Shenzhen University}\quad \mbox{\textsuperscript{4}Sun Yat-sen University}\quad \mbox{\textsuperscript{5}Cornell University}\par}
{\small * Corresponding author.\par}
\vspace{6pt}
\normalfont\normalsize\noindent
#1%
\par\vspace{3pt}
\noindent{\sffamily\small\bfseries Website:} \url{https://jiaweiwang-ai.github.io/Triloupe}
\end{tcolorbox}
\vspace{10pt}
}]}
\fi
\begin{document}
\paperfront{%
Taxonomic identification and discovery are essential to insect biodiversity surveys, where specimens accumulate far faster than experts can examine them. Existing automated methods compare a specimen with known species and make a taxonomic decision from similarity, confidence, or hierarchical scores, or from a multimodal large language model's comparison of retrieved references. However, these methods decide from evidence that is fixed in advance. They cannot reason over image, DNA, and taxonomic text evidence jointly or acquire further evidence when a known or an undescribed species closely resembles its known relatives. To address this limitation, we propose \method, a self-evolving multimodal agent for hierarchical taxonomic identification and discovery that takes image, DNA, or paired queries, reasons over image, DNA, and taxonomic text evidence jointly, and answers at the most specific rank that the evidence supports. \method consists of two components. First, progressive tri-modal evidence reasoning uses a taxonomic harness of tools and skills to retrieve reference evidence step by step and to combine whichever modalities are available, through the model's own comparison or through tools that compute on their features. Second, taxonomic harness self-improvement records harness versions with their reasoning traces and scores in an evolution history graph. Over this graph, it iterates Taxonomic Harness Analysis, Evolution, and Evaluation to improve the tools and skills on both identification and discovery. To evaluate both tasks, we build BIOSCAN-Nova on BIOSCAN-5M, the first multimodal benchmark for hierarchical taxonomic identification and discovery.
Extensive experiments on BIOSCAN-Nova show that \method achieves the highest joint identification and discovery score with both image queries and DNA queries.}

\section{Introduction}
\label{sec:intro}

\suppressfloats[t]
\begin{table}[t]
\centering
\caption{Capabilities of the compared methods as configured in our experiments. I/T/D: image, taxonomic text, and DNA evidence. Unseen ID: identifying species whose references are added only at test time. Disc.: assigning no species to undescribed species. Hier.: placing them at a higher rank. Joint: image and DNA in one decision. Interp.: natural-language reasoning. Self-Imp.: revising its own decision procedure.}
\label{tab:capability}
\footnotesize
\setlength{\tabcolsep}{2pt}
\resizebox{\columnwidth}{!}{%
\begin{tabular}{@{}llcccccc@{}}
\toprule
Method & Modality & Unseen ID & Disc. & Hier. & Joint & Interp. & Self-Imp. \\
\midrule
CLIBD & I, T, D & \cmark & \xmark & \xmark & \xmark & \xmark & \xmark \\
BioCLIP 2/2.5 & I, T & \cmark & \xmark & \xmark & \xmark & \xmark & \xmark \\
MSP/Energy/ViM/kNN & I, D & \xmark & \cmark & \xmark & \xmark & \xmark & \xmark \\
MCM & I, T, D & \xmark & \cmark & \xmark & \xmark & \xmark & \xmark \\
E-HND/HSC/ProHOC & I, D & \xmark & \cmark & \cmark & \xmark & \xmark & \xmark \\
DeepTaxon & I, T & \cmark & \cmark & \xmark & \xmark & \cmark & \xmark \\
\midrule
\method{}\footnotemark{} (ours) & I, T, D & \cmark & \cmark & \cmark & \cmark & \cmark & \cmark \\
\bottomrule
\end{tabular}}
\end{table}

\begin{figure*}[t]
\centering
\includegraphics[width=\textwidth]{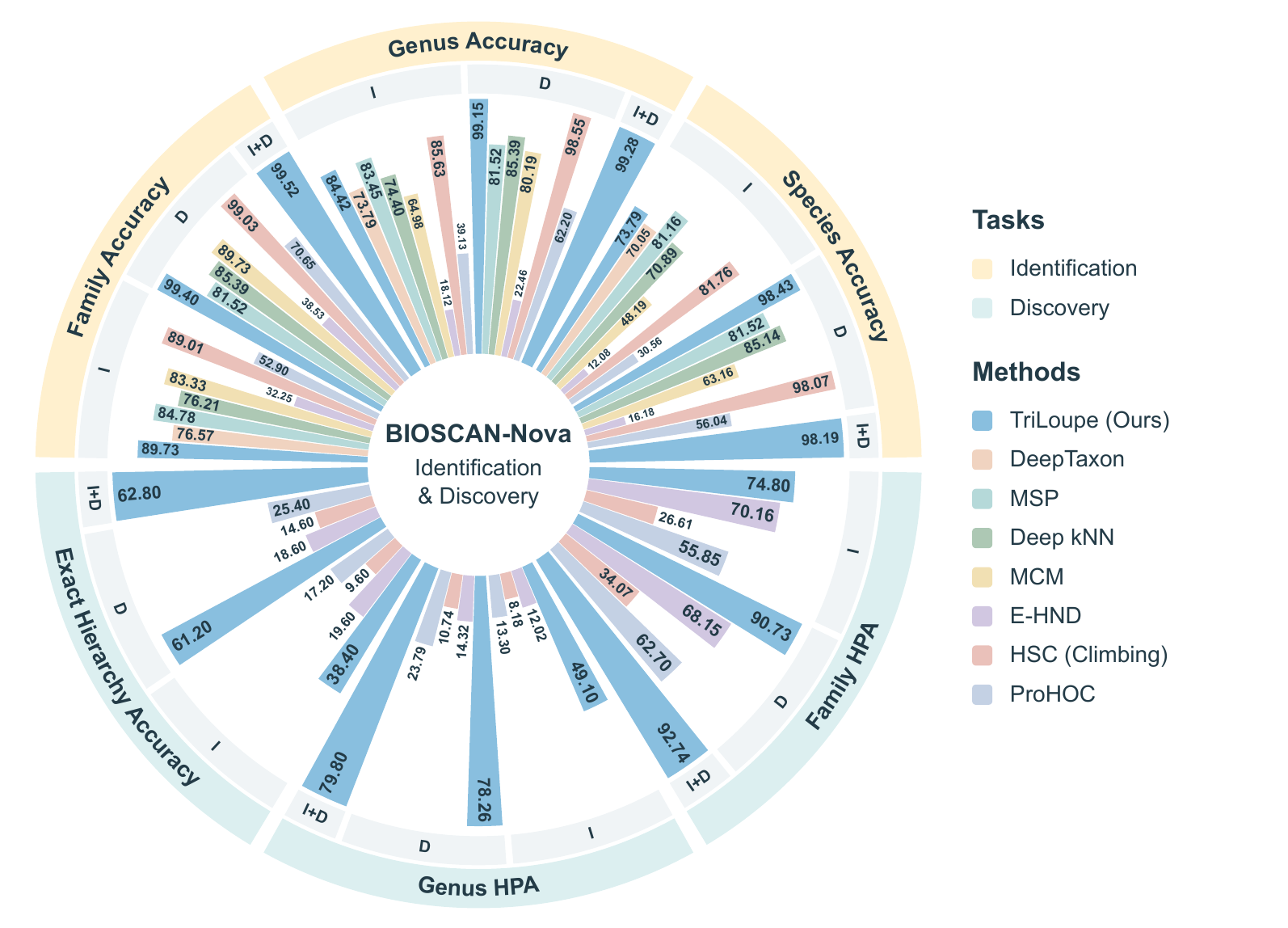}
\caption{\textbf{Hierarchical taxonomic identification and discovery on BIOSCAN-Nova.}
The upper half shows family, genus, and species accuracy on seen species. The lower half shows family and genus Hierarchical Prefix Accuracy (HPA) and Exact Hierarchy Accuracy for discovery.
Within each sector, results are grouped by query modality: image (I), DNA (D), or both (I+D).
Bar lengths are normalized by the highest score for each metric, with original scores displayed.}
\label{fig:main-results-overview}
\end{figure*}

\looseness=-1 Most insect species have yet to be described, with an estimated 80\% still undiscovered~\cite{stork2018species}.\footnotetext{Named after the loupe, a taxonomist's hand lens, one per modality.} A biodiversity survey therefore has to identify each specimen when its species is known and recognize when it may represent an undescribed one~\cite{meier2024holistic}. Taxonomists handle both through integrative taxonomy, weighing morphology and DNA sequences together and checking them against the taxonomic classification of known species~\cite{dayrat2005towards,schlicksteiner2010integrative,padial2010integrative}. They also examine evidence progressively, for example by sorting specimens with DNA barcodes first and then checking the morphology of selected specimens, so that what is examined next depends on what the evidence so far shows~\cite{hartop2022lit,yeates2011integrative}. This practice does not scale to modern surveys, which collect millions of specimens while each one has to be examined by a specialist~\cite{meier2024holistic,page2016dark,gharaee2024bioscan}. Automated methods are therefore needed that identify known species and place undescribed species in the taxonomic hierarchy.

Existing automated methods cover only part of this practice, as \cref{tab:capability} summarizes. They either score a specimen against known species within a single modality or have a multimodal large language model compare it with retrieved reference images, and then accept the best match, reject it, or back off to a higher rank~\cite{gong2025clibd,gu2025bioclip2,hendrycks2017baseline,sun2022knn,ming2022mcm,pyakurel2024ehnd,goren2024hsc,wallin2025prohoc,wang2026deeptaxon_kdd}. However, all of these methods decide from evidence that is fixed in advance, which is one modality or one preset group of reference images. This is a problem for discovery, because a specimen of an undescribed species still looks very similar to its closest known relatives, and a high similarity score alone cannot distinguish it from a known species. Settling such a case requires more evidence, such as the DNA barcode or further reference specimens. Existing methods cannot obtain this evidence, so the specimen is easily mistaken for a known species or placed at the wrong rank.

We address this limitation with a multimodal agent that decides through tools and skills. Such an agent takes a query with an image, a DNA barcode, or both, reasons over image, DNA, and taxonomic text evidence jointly, and answers at the most specific rank that the evidence supports, i.e., with a species for a known species and with a higher rank for an undescribed one. Most importantly, its tools and skills are explicit, so the agent can revise them from its own mistakes and thereby improve itself.

Following this idea, we propose \method, a self-evolving agent that jointly reasons over image, DNA, and taxonomic text evidence for hierarchical taxonomic identification and discovery. \method consists of two components. Progressive tri-modal evidence reasoning equips a frozen multimodal model with a taxonomic harness of tools and skills, through which the model retrieves reference images, DNA barcodes, and their taxonomic text step by step and combines them by comparing the references itself or through tools that compute on their similarities and features. Taxonomic harness self-improvement then lets the same frozen model revise this harness, because how evidence should be weighed differs across taxa and is hard to specify by hand. It records every harness version with its reasoning traces and scores in an evolution history graph and iterates Taxonomic Harness Analysis, Evolution, and Evaluation over this graph.

To evaluate identification and discovery together, we build BIOSCAN-Nova on BIOSCAN-5M~\cite{gharaee2024bioscan}. It withholds species from its taxonomic reference library by their year of description to simulate undescribed species. Under image, DNA, and paired queries, it evaluates both the identification of known species and the placement of undescribed species at the most specific rank the library supports. As shown in \cref{fig:main-results-overview}, \method achieves competitive identification accuracy while substantially improving the hierarchical placement of undescribed species. Its strongest joint performance comes from paired image and DNA queries ($J=94.05$). Our contributions are as follows.
\begin{itemize}[leftmargin=*,nosep]
    \item \looseness=-1 We propose \method, a self-evolving multimodal agent that decides through an explicit taxonomic harness of tools and skills. It handles image, DNA, and paired queries, reasons over the available evidence jointly, places each specimen at the most specific rank that the evidence supports, and improves its own harness from its reasoning traces.
    \item We build BIOSCAN-Nova, the first multimodal benchmark for hierarchical taxonomic identification and discovery. It withholds species described in or after 2010 to simulate undescribed species.
    \item Extensive experiments on BIOSCAN-Nova show that \method raises the joint score $J$ of identification and discovery over the strongest baseline from 48.34 to 71.52 with image queries and from 62.81 to 93.70 with DNA queries. It also generalizes to unseen species and remains effective when a reference modality is missing.
\end{itemize}

\begin{figure*}[tp]
\centering
\includegraphics[width=\textwidth]{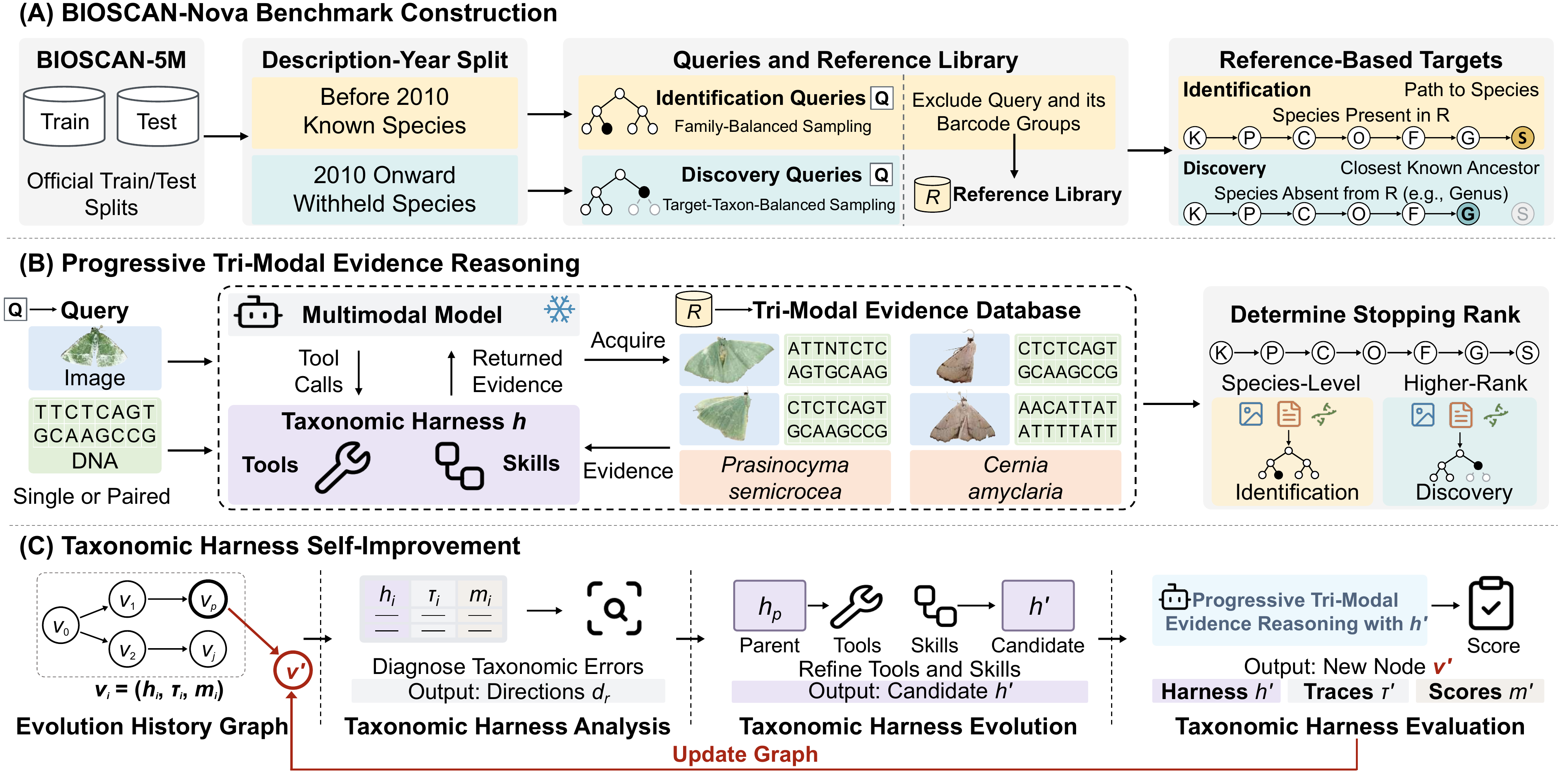}
\caption{\textbf{Overview of \method.} \textbf{(A)} BIOSCAN-Nova divides species at 2010 by their year of description into known species, which form the taxonomic reference library, and withheld species, which supply the discovery queries. \textbf{(B)} In progressive tri-modal evidence reasoning, a frozen model uses the taxonomic harness to acquire evidence from the tri-modal evidence database built on this library and predicts a taxonomic path. \textbf{(C)} Taxonomic harness self-improvement iterates analysis, evolution, and evaluation over the evolution history graph to revise the tools and skills of the harness.}
\label{fig:overview}
\end{figure*}

\section{Related Work}
\label{sec:related}

\paragraph{Taxonomic Identification and Discovery.}
Automated identification mostly matches a specimen to references in a learned embedding space of images, DNA barcodes, and taxonomic names~\cite{stevens2024bioclip,gu2025bioclip2,arias2026barcodebert,gong2025clibd}. Discovery builds on such representations by rejecting specimens with low scores~\cite{hendrycks2017baseline,liu2020energy,wang2022vim,sun2022knn,ming2022mcm} or by assigning them to a higher rank, known as hierarchical novelty detection~\cite{pyakurel2024ehnd,goren2024hsc,wallin2025prohoc}. A recent benchmark evaluates the rejection of undescribed insect species from images alone~\cite{chen2025openinsect}, and DeepTaxon lets a fine-tuned multimodal large language model compare the query image with a preset group of retrieved reference images~\cite{wang2026deeptaxon_kdd}. All of these methods fix the evidence of a decision before inference, whereas \method lets the model decide for each specimen which image, DNA, and text evidence to examine and at which rank to stop. BIOSCAN-Nova, in turn, is the first multimodal benchmark that evaluates identification and hierarchical discovery together.

\paragraph{Multimodal Reasoning Agents.}
Large language models can act as agents that interleave reasoning with tool calls~\cite{yao2023react}, compose perception modules into programs for visual questions~\cite{gupta2023visual,suris2023vipergpt}, and support fine-grained recognition with attribute descriptions~\cite{liu2024democratizing,he2025finedefics}. However, their evidence comes from the input image and the model's own knowledge, and their tools and instructions are fixed by hand. A taxonomic decision instead compares the specimen with reference images, DNA barcodes, and taxonomic text, and how this evidence should be weighed differs across taxa. \method therefore grounds each decision in reference evidence that its tools retrieve and compute on, and revises its tools and skills from experience.

\paragraph{Self-Improving Agents.}
Existing self-improving agents search over agent designs or rewrite their own code~\cite{hu2025adas,rsiGodel,rsiDgm}, optimize prompts, workflows, memories, or tool libraries~\cite{zhang2025aflow,agrawal2026gepa,cheng2024trace,shinn2023reflexion,wang2025awm,gao2024clova,chen2024genome}, or let a model revise a whole harness from the code and execution feedback of earlier versions~\cite{rsiMeta}. None of them addresses taxonomy, where one harness must serve identification and discovery together, and a rule that accepts species matches more readily raises identification accuracy but lets undescribed species pass as known ones. \method therefore records every harness version with its reasoning traces and its scores on both tasks in an evolution history graph, from which the model diagnoses recurring errors and revises the tools and skills of a parent chosen among all versions.

\section{Methodology}
\label{sec:method}

As \cref{fig:overview} shows, we first formulate the task and build the BIOSCAN-Nova benchmark (\cref{sec:task,sec:bioscan-nova}), then present progressive tri-modal evidence reasoning, in which a frozen multimodal model makes each decision through a taxonomic harness of tools and skills (\cref{sec:retrieval}), and finally taxonomic harness self-improvement (\cref{sec:evolution}).

\subsection{Problem Formulation}
\label{sec:task}

We formulate hierarchical taxonomic identification and discovery as taxonomic path prediction. A query $q$ is a specimen represented by its image, its DNA barcode, or both. Existing taxonomic knowledge is given as a taxonomic reference library $\mathcal{R}$ of specimens labeled at seven ranks, namely kingdom, phylum, class, order, family, genus, and species. Given $q$ and $\mathcal{R}$, a model predicts a taxonomic path $\hat{\mathbf{y}}_q$, i.e., the taxa of $q$ from kingdom down to a rank chosen by the model. The ground-truth path $\mathbf{y}_q^\ast$ depends on whether $\mathcal{R}$ contains the species of $q$. If it does, the task is \emph{identification}, and $\mathbf{y}_q^\ast$ ends at the species. If it does not, the task is \emph{discovery}, and $\mathbf{y}_q^\ast$ ends at the closest known ancestor of $q$, i.e., the most specific taxon of $q$ that has a species in $\mathcal{R}$, such as its genus or family. The model is not told which case applies, so it has to decide for every query both the taxa on the path and the rank at which the path ends.

\subsection{BIOSCAN-Nova Benchmark}
\label{sec:bioscan-nova}

Evaluating discovery requires species that are verifiably absent from the reference library, which existing benchmarks do not provide. We therefore build BIOSCAN-Nova on BIOSCAN-5M~\cite{gharaee2024bioscan}, which provides insect specimens with images, DNA barcodes, and taxonomic labels. We use its specimens that have a DNA barcode and are labeled down to the species, keep its official training and test splits, and add the discovery setting in three steps (\cref{fig:overview}(A)).

\begingroup
\makeatletter
\renewcommand{\paragraph}{\@startsection{paragraph}{4}{\z@}%
  {6pt plus 1pt minus 1pt}{-1em}{\normalfont\normalsize\bfseries}}
\makeatother
\paragraph{Simulating Discovery with a 2010 Cutoff.}
Species become known over time, so we simulate discovery by the year in which each species was described. Species described in or after 2010 are withheld and serve as undescribed species, and all other species are known species. The same species are withheld in the training and test splits. We choose 2010 because it yields a taxonomically diverse discovery set while most species remain known. This withholds 612 of the 11,846 species in the training split.
\par
\endgroup

\paragraph{Taxonomic Reference Library.}
During training, the taxonomic reference library $\mathcal{R}$ contains specimens from the remaining 11,234 species. At test time, we follow BIOSCAN-5M by adding reference specimens for 914 additional species to evaluate identification on unseen species.

\paragraph{Identification and Discovery Queries.}
\looseness=-1 We construct training queries from the official BIOSCAN-5M training split. Specimens whose species are represented in the reference library $\mathcal{R}$ provide identification queries. Those whose species are absent from $\mathcal{R}$ provide discovery queries. To limit evaluation cost while preserving taxonomic diversity, we sample 2,000 identification queries balanced across families. For discovery, we group specimens by the most specific taxon in their lineage represented in $\mathcal{R}$, such as their genus or family. We sample 2,000 queries balanced across these groups. To prevent exact DNA barcode matches between queries and references, we exclude from $\mathcal{R}$ all specimens that share a barcode with any training identification query. Sampling ensures that at least one reference specimen remains for every identification species in the training split.

\looseness=-1 We construct test queries from the official BIOSCAN-5M test split. We sample 500 identification queries from species represented in $\mathcal{R}$, balancing across families. From species absent from $\mathcal{R}$, we sample 500 discovery queries using the same taxonomic grouping and balancing rule as in training. We also draw on the \emph{unseen} split to evaluate how well identification generalizes to species absent from training. We sample 500 additional identification queries from the unseen test specimens, again balancing across families. Appendix~A provides the full construction procedure and statistics.

\subsection{Progressive Tri-Modal Evidence Reasoning}
\label{sec:retrieval}

Retrieving the most similar reference specimens does not settle the taxonomic path of a query, because an undescribed species closely resembles its closest known relatives. We therefore propose progressive tri-modal evidence reasoning, in which a frozen multimodal model, equipped with tools and skills, acquires image, DNA, and taxonomic text evidence step by step and reasons over it to predict the path (\cref{fig:overview}(B)). This reasoning comprises the model's own comparison of the acquired evidence and the analysis that tools perform on its features, e.g., on query--reference similarities.

\paragraph{Tri-Modal Evidence Database.}
We organize $\mathcal{R}$ into a tri-modal evidence database, in which each reference specimen contributes an image, a DNA barcode, and its taxonomic text, i.e., its taxonomic labels at the seven ranks written as text, and in which the specimens are grouped by species. Images provide morphological evidence, DNA barcodes provide molecular evidence that separates species that look alike, and taxonomic text relates both to the taxonomic hierarchy by showing which species share a genus or a family.

\paragraph{Taxonomic Harness.}
\looseness=-1 The model accesses and uses this database through a taxonomic harness $h=(\mathcal{T},\mathcal{S})$ of tools and skills. The frozen model and this harness together form the \method agent. Tools $\mathcal{T}$ are executable programs that acquire evidence and compute on it. We initialize $\mathcal{T}$ with an image cropping tool for inspecting local morphology and with image and DNA retrieval tools built on CLIBD~\cite{gong2025clibd} (Appendix~C.1). Each retrieval tool returns a ranked list of candidate species, each with its similarity to the query, its taxonomic text, and a link to all reference specimens of this species. For queries with an image, tools can additionally read the precomputed outputs of a Jev decision model~\cite{jevany2026}, which compares the query image with the reference images of the two top-ranked candidate species and chooses one of them or abstains when neither matches. As it judges only two given candidate species and outputs no taxonomic path, it cannot perform identification or discovery on its own and serves only as a tool. Skills $\mathcal{S}$ are natural-language instructions on how to use these tools to reach a taxonomic decision, i.e., which candidate species to compare, how to reconcile image and DNA evidence, and at which rank to stop. We initialize $\mathcal{S}$ with one basic skill that states these steps only in general terms (Appendix~C.2).

\paragraph{Progressive Evidence Reasoning.}
Guided by the skills, the model decides for each query which evidence to acquire and how to reason over it. For a query with an image, a DNA barcode, or both, it retrieves candidate species in the query modalities, with their reference specimens and taxonomic text. It reasons over this evidence jointly, either by comparing the query with the reference specimens itself or through tools that compute on the features of the evidence. As long as the evidence remains inconclusive, it acquires more, e.g., further reference specimens, a cropped image region, or additional candidate species. Finally, it answers at the most specific rank that the evidence supports. It outputs a species only when the evidence singles out one candidate species, and otherwise ends the path at the most specific taxon that the supported candidate species share according to their taxonomic text, such as their genus or family, which marks the query as a potential undescribed species. The reasoning trace records the tool calls and the reasoning that led to this path, and \cref{sec:evolution} builds on these traces.

\subsection{Taxonomic Harness Self-Improvement}
\label{sec:evolution}

\looseness=-1 The reasoning above is only as good as the taxonomic harness that guides it, and a good harness is hard to write by hand. How evidence should be weighed differs across taxa, and a rule that favors identification can suppress discovery. Since the tools and skills of the harness are explicit, we let the same frozen model revise them from its own mistakes on the training queries. We build on Meta-Harness~\cite{rsiMeta}, in which a model revises a harness from the code, scores, and execution traces of earlier versions, and adapt it to taxonomy in two respects. We record the history as an evolution history graph, which shows from which version every revision was derived, and we score every version on identification and discovery together, so that the model sees when one task gains at the expense of the other. Self-improvement runs for $B$ iterations, each consisting of Taxonomic Harness Analysis, Evolution, and Evaluation (\cref{fig:overview}(C), Appendices~C.3 and~C.4).

\paragraph{Evolution History Graph.}
At iteration $r$, the graph $\mathcal{G}_r=(\mathcal{V}_r,\mathcal{E}_r)$ contains one node $v_i=(h_i,\tau_i,\mathbf{m}_i)$ for every evaluated harness version. Here $h_i$ is the harness, $\tau_i$ are the reasoning traces that it produces on a fixed set of evolution queries sampled from the training queries (\cref{sec:setup}), and $\mathbf{m}_i$ collects its identification, discovery, and joint scores. An edge $(v_i,v_j)\in\mathcal{E}_r$ states that $h_j$ was derived by revising $h_i$, and $\mathcal{G}_0$ contains only the node of the initial harness.

\paragraph{Taxonomic Harness Analysis.}
The model first inspects the scores in $\mathcal{G}_r$ and the reasoning traces of failed queries with their reference evidence, and looks for errors that recur across queries, such as confusing closely related species, mishandling conflicting image and DNA evidence, or ending the path at a rank that is too specific or too coarse. It summarizes the diagnosis as one improvement direction $d_r$, which names the error to address and the tools or skills to revise.

\paragraph{Taxonomic Harness Evolution.}
\looseness=-1 Guided by $d_r$, the model selects the most promising parent node $v_p\in\mathcal{V}_r$ and revises its harness $h_p$ into a candidate $h'$ by changing tools, skills, or both. For example, an evolved tool may aggregate the similarities between the query image and all reference images of a candidate species, verify at the sequence level how much of the query barcode recurs in its reference barcodes, or fuse image and DNA evidence into the support for ending the path at the species, genus, or family rank (\cref{sec:cases}), and an evolved skill may refine how the model reconciles the two modalities. Evolved tools may fit lightweight scoring functions on the training data, while the multimodal model stays frozen.

\paragraph{Taxonomic Harness Evaluation.}
The same model then executes $h'$ on the evolution queries, which yields its reasoning traces $\tau'$ and its scores $\mathbf{m}'$, including the joint score $J$ of identification and discovery (\cref{sec:metrics}). We add the node $v'=(h',\tau',\mathbf{m}')$ and the edge $(v_p,v')$ to obtain $\mathcal{G}_{r+1}$ whether or not $h'$ improves on its parent, so that unsuccessful revisions also inform later iterations. After $B$ iterations, we select the harness with the highest $J$ as the final harness $h^\ast$. Self-improvement uses only training data, and $h^\ast$ stays fixed at test time.

\section{Experiments}
\label{sec:experiments}

We evaluate \method through five research questions. \textbf{RQ1}: Can \method outperform existing methods in taxonomic identification and discovery? \textbf{RQ2}: How does it compare with existing methods in identifying seen and unseen species? \textbf{RQ3}: How robust is it to missing reference evidence modalities? \textbf{RQ4}: How much does progressive tri-modal evidence reasoning contribute? \textbf{RQ5}: How does self-improvement improve identification and discovery?

\subsection{Experimental Setup}
\label{sec:setup}

\paragraph{Datasets.}
We conduct all experiments on BIOSCAN-Nova (\cref{sec:bioscan-nova}). Its test set contains 500 seen, 500 unseen, and 500 discovery queries, each evaluated as an image, a DNA, and a paired query. The test-time library holds 294,150 specimens from 12,148 species, i.e., the 11,234 known and 914 unseen species. Taxonomic harness self-improvement uses the 2,000 identification and 2,000 discovery training queries and the library without the unseen species (Appendix~A).

\begin{table*}[tp]
\centering
\caption{\textbf{Joint identification and discovery performance (RQ1).} Results on seen-species identification and discovery queries (\%, $\uparrow$). Bold/underline mark the best/second-best values per metric across the table. I/D/T denote image/DNA/taxonomic text. A dash denotes no reference evidence or an unsupported metric. \textit{w/o Evo.} denotes the initial harness. $^{\dagger}$Zero-shot uses DeepSeek-V4.1-Flash with \method's prompt but no reference evidence.}
\label{tab:joint-performance}
\label{tab:discovery}
\footnotesize
\setlength{\tabcolsep}{3pt}
\begin{tabular*}{\textwidth}
{@{}llcc@{\extracolsep{\fill}}cccccc@{}}
\toprule
\multirow{2}{*}{\textbf{Type}} & \multirow{2}{*}{\textbf{Method}}
& \multirow{2}{*}{\textbf{Query}} & \multirow{2}{*}{\textbf{Evidence}}
& \multicolumn{1}{c}{\textbf{Identification}}
& \multicolumn{4}{c}{\textbf{Discovery}}
& \multirow{2}{*}{\textbf{J}}\\
\cmidrule(lr){5-5}
\cmidrule(lr){6-9}
& & & & \textbf{Seen Acc} & \textbf{DA} & \textbf{EH Acc}
& $\overline{\textbf{HPA}}$ & \textbf{DS} & \\
\midrule
\multirow{12}{*}{\shortstack[l]{Score-Based\\Methods}} & MSP~\cite{hendrycks2017baseline} & I & - & 81.16 & 51.00 & - & - & - & -\\
& Deep kNN~\cite{sun2022knn} & I & I & 70.89 & 61.00 & - & - & - & -\\
& MCM~\cite{ming2022mcm} & I & T & 48.19 & 15.00 & - & - & - & -\\
& E-HND~\cite{pyakurel2024ehnd} & I & - & 12.08 & 94.00 & 19.60 & 72.64 & 68.11 & 20.52\\
& HSC (Climbing)~\cite{goren2024hsc} & I & - & 81.76 & 49.80 & 9.60 & 36.16 & 34.31 & 48.34\\
& ProHOC~\cite{wallin2025prohoc} & I & - & 30.56 & 89.40 & 17.20 & 67.11 & 63.16 & 41.19\\
\cmidrule(l){2-10}
& MSP~\cite{hendrycks2017baseline} & D & - & 81.52 & 95.60 & - & - & - & -\\
& Deep kNN~\cite{sun2022knn} & D & D & 85.14 & 98.00 & - & - & - & -\\
& MCM~\cite{ming2022mcm} & D & T & 63.16 & 47.40 & - & - & - & -\\
& E-HND~\cite{pyakurel2024ehnd} & D & - & 16.18 & \underline{98.80} & 18.60 & 75.57 & 70.75 & 26.34\\
& HSC (Climbing)~\cite{goren2024hsc} & D & - & 98.07 & 53.20 & 14.60 & 39.80 & 38.12 & 54.90\\
& ProHOC~\cite{wallin2025prohoc} & D & - & 56.04 & 97.60 & 25.40 & 75.42 & 71.44 & 62.81\\
\midrule
\multirow{10}{*}{\shortstack[l]{LLM-Based\\Methods}} & DeepTaxon~\cite{wang2026deeptaxon_kdd} & I & I+T & 70.05 & 13.00 & - & - & - & -\\
& Zero-shot$^{\dagger}$~\cite{deepseek2026v41flash} & I & - & 0.24 & 63.80 & 1.60 & 37.32 & 36.00 & 0.48\\
& \method{} w/o Evo. (Ours) & I & I+D+T & 68.24 & 34.60 & 18.00 & 31.09 & 29.72 & 41.41\\
& \method{} (Ours) & I & I+D+T & 73.79 & 81.00 & 38.40 & 73.26 & 69.39 & 71.52\\
\cmidrule(l){2-10}
& Zero-shot$^{\dagger}$~\cite{deepseek2026v41flash} & D & - & 0.00 & 2.60 & 0.00 & 1.24 & 1.26 & 0.00\\
& \method{} w/o Evo. (Ours) & D & I+D+T & 98.07 & 83.60 & 53.60 & 77.53 & 74.98 & 84.98\\
& \method{} (Ours) & D & I+D+T & \textbf{98.43} & \textbf{99.20} & \underline{61.20} & \underline{93.08} & \underline{89.40} & \underline{93.70}\\
\cmidrule(l){2-10}
& Zero-shot$^{\dagger}$~\cite{deepseek2026v41flash} & I+D & - & 0.60 & 6.20 & 0.00 & 3.72 & 3.54 & 1.03\\
& \method{} w/o Evo. (Ours) & I+D & I+D+T & 97.34 & 66.60 & 40.20 & 61.59 & 59.25 & 73.66\\
& \method{} (Ours) & I+D & I+D+T & \underline{98.19} & \textbf{99.20} & \textbf{62.80} & \textbf{93.95} & \textbf{90.25} & \textbf{94.05}\\
\bottomrule
\end{tabular*}
\end{table*}

\paragraph{Evaluation Metrics.}
\label{sec:metrics}
Existing metrics score identification and discovery separately, and we adopt them. For identification, we report macro-averaged Top-1 accuracy at the family, genus, and species ranks on seen and unseen queries~\cite{gharaee2024bioscan,gong2025clibd}, and Seen Acc denotes the species-level accuracy on seen queries. For discovery, Discovery Abstention (DA) is the fraction of discovery queries assigned no species, i.e., the complement of the false positive rate in out-of-distribution detection~\cite{liu2020energy,sun2022knn,ming2022mcm}. Exact Hierarchy Accuracy (EH Acc) is the fraction of discovery queries whose predicted path equals the ground-truth path, as required in hierarchical novelty detection~\cite{lee2018hierarchical,pyakurel2024ehnd,wallin2025prohoc}.

These metrics leave two gaps. First, neither discovery metric credits a placement that is correct only down to some rank. For example, when the genus of an undescribed species is in the library, a model that stops at the correct family receives zero under EH Acc, the same as a model that places the specimen in a wrong order. We introduce Hierarchical Prefix Accuracy ($\mathrm{HPA}_r$), the fraction of discovery queries whose ground-truth path reaches rank $r$ that are assigned no species and placed correctly down to $r$. $\mathrm{HPA}_r$ thus measures how far down a placement is correct, and EH Acc whether it also ends at exactly the right rank. Second, separate metrics cannot rank methods, since rejecting every specimen yields a DA of 100\% but identifies no species. We therefore define the Discovery Score (DS) as the average of DA, EH Acc, and $\mathrm{HPA}_r$ at the five ranks from phylum to genus, and the joint score $J$ as the harmonic mean of DS and Seen Acc ($A_{\mathrm{seen}}$), the common way to combine two competing accuracies~\cite{xian2017zero,lee2018hierarchical,gharaee2024bioscan},
\begin{align}
    \mathrm{DS}&=\frac{\mathrm{DA}+\mathrm{EH\,Acc}+\sum_{r\in\mathcal{L}_D}\mathrm{HPA}_r}{7},\label{eq:discovery}\\
    J&=\frac{2A_{\mathrm{seen}}\mathrm{DS}}{A_{\mathrm{seen}}+\mathrm{DS}},\label{eq:joint}
\end{align}
where $\mathcal{L}_D$ contains these five ranks and $\overline{\mathrm{HPA}}$ is the mean of $\mathrm{HPA}_r$ over them. $J$ excludes unseen queries because methods with a fixed label set cannot identify their species (Appendix~B.1).

\paragraph{Implementation Details.}
\method uses DeepSeek-V4.1-Flash~\cite{deepseek2026v41flash} as the frozen multimodal model for both taxonomic reasoning and taxonomic harness self-improvement, and its retrieval tools use the frozen CLIBD encoders~\cite{gong2025clibd}. The Jev decision model uses a Qwen3.5-4B backbone~\cite{qwen35_4b} that we fine-tune on training images of BIOSCAN-5M. Self-improvement runs for $B=8$ iterations. In every iteration, the model can read all 4,000 training queries with their ground-truth paths and the library without the unseen species, e.g., to fit tool parameters. Since executing a harness on all training queries is expensive, Taxonomic Harness Evaluation uses a fixed subset of 198 evolution queries, with 66 image, 66 DNA, and 66 paired queries, each comprising 33 identification and 33 discovery queries. We select the harness with the highest $J$ on the evolution queries and apply this single harness to all query types at test time. Baselines and the remaining settings are given in Appendices~B.2 and~C.4.

\subsection{Main Results (RQ1)}
\label{sec:mainexp}
\label{sec:discovery-experiment}

We compare \method with two groups of baselines under image (I), DNA (D), and paired (I+D) queries. Score-based methods comprise the threshold-based rejection methods MSP~\cite{hendrycks2017baseline}, Deep kNN~\cite{sun2022knn}, and MCM~\cite{ming2022mcm} and the hierarchical prediction methods E-HND~\cite{pyakurel2024ehnd}, HSC~\cite{goren2024hsc}, and ProHOC~\cite{wallin2025prohoc}. LLM-based methods comprise DeepTaxon~\cite{wang2026deeptaxon_kdd} and Zero-shot~\cite{deepseek2026v41flash}. We also evaluate the initial harness (w/o Evo.) to measure the contribution of taxonomic harness self-improvement. Baseline details are given in Appendix~B.2.

According to \cref{tab:joint-performance}, we draw the following observations, with gains given in relative terms.
(1) \method achieves the best overall performance on taxonomic identification and discovery across all query settings. For image and DNA queries, \method improves the joint score $J$ over the strongest baselines, HSC and ProHOC, by 47.95\% and 49.18\%, respectively. Moreover, queries with two modalities (I+D) yield the highest $J$, exceeding the image-only setting by 31.50\%.
(2) \method not only recognizes undescribed species but also places them more accurately within the taxonomic hierarchy. For DNA queries, \method improves EH Acc over the strongest baseline, ProHOC, by 140.94\%, whereas DA increases by only 1.64\%. This pattern suggests that the gain primarily stems from more precise taxonomic placement rather than increased abstention. It is consistent with progressive evidence reasoning, which stops each reasoning path at the deepest taxonomic rank supported by the available evidence.
(3) Taxonomic harness self-improvement consistently strengthens joint identification and discovery. Compared with the initial harness (w/o Evo.), the evolved \method increases $J$ by 72.71\%, 10.26\%, and 27.68\% for image, DNA, and paired queries, respectively, and raises both Seen Acc and DS in each of them. Overall, unlike the baselines, which decide from evidence fixed in advance, \method is strong at both identification and discovery, and taxonomic harness self-improvement strengthens both in every query setting.

\begin{table*}[tp]
\centering
\caption{\textbf{Species identification generalization (RQ2).} Comparison of score-based and LLM-based methods on seen- and unseen-species identification queries. Scores are macro-averaged Top-1 accuracy (\%, $\uparrow$). Bold indicates the best result per metric within each method category and query modality. Modality notation, \textit{w/o Evo.}, and $^{\dagger}$Zero-shot follow \cref{tab:joint-performance}.}
\label{tab:classification}
\footnotesize
\setlength{\tabcolsep}{3pt}
\begin{tabular*}{\textwidth}
{@{}llcc@{\extracolsep{\fill}}cccccc@{}}
\toprule
\multirow{2}{*}{\textbf{Type}} & \multirow{2}{*}{\textbf{Method}}
& \multirow{2}{*}{\textbf{Query}}
& \multirow{2}{*}{\textbf{Evidence}}
& \multicolumn{3}{c}{\textbf{Seen}}
& \multicolumn{3}{c}{\textbf{Unseen}}\\
\cmidrule(lr){5-7}
\cmidrule(l){8-10}
& & & & \textbf{Family} & \textbf{Genus} & \textbf{Species}
& \textbf{Family} & \textbf{Genus} & \textbf{Species}\\
\midrule
\multirow{5}{*}{\shortstack[l]{Score-Based\\Methods}} & CLIBD~\cite{gong2025clibd,gharaee2024bioscan} & I & I & \textbf{89.25} & \textbf{85.87} & \textbf{81.28} & \textbf{95.47} & \textbf{87.48} & \textbf{63.67}\\
& CLIBD~\cite{gong2025clibd,gharaee2024bioscan} & I & D & 80.31 & 66.06 & 53.99 & 89.15 & 64.77 & 28.93\\
& BioCLIP 2~\cite{gu2025bioclip2} & I & T & 66.91 & 50.85 & 37.44 & 81.74 & 45.11 & 5.54\\
& BioCLIP 2.5~\cite{imageomics2026bioclip25} & I & T & 78.26 & 63.77 & 47.22 & 88.11 & 61.28 & 12.43\\
\cmidrule(l){2-10}
& CLIBD~\cite{gong2025clibd,gharaee2024bioscan} & D & D & \textbf{99.03} & \textbf{98.79} & \textbf{98.55} & \textbf{100.00} & \textbf{99.47} & \textbf{97.81}\\
\midrule
\multirow{10}{*}{\shortstack[l]{LLM-Based\\Methods}} & DeepTaxon~\cite{wang2026deeptaxon_kdd} & I & I+T & 76.57 & 73.79 & 70.05 & 71.07 & 64.52 & 43.25\\
& Zero-shot$^{\dagger}$~\cite{deepseek2026v41flash} & I & - & 6.28 & 1.33 & 0.24 & 13.44 & 1.05 & 0.00\\
& \method{} w/o Evo. (Ours) & I & I+D+T & 77.78 & 74.64 & 68.24 & 77.68 & 70.80 & 22.11\\
& \method{} (Ours) & I & I+D+T & \textbf{89.73} & \textbf{84.42} & \textbf{73.79} & \textbf{95.19} & \textbf{87.20} & \textbf{55.73}\\
\cmidrule(l){2-10}
& Zero-shot$^{\dagger}$~\cite{deepseek2026v41flash} & D & - & 0.48 & 0.00 & 0.00 & 0.37 & 0.00 & 0.00\\
& \method{} w/o Evo. (Ours) & D & I+D+T & 98.07 & 98.07 & 98.07 & 96.56 & 96.30 & 72.12\\
& \method{} (Ours) & D & I+D+T & \textbf{99.40} & \textbf{99.15} & \textbf{98.43} & \textbf{100.00} & \textbf{100.00} & \textbf{100.00}\\
\cmidrule(l){2-10}
& Zero-shot$^{\dagger}$~\cite{deepseek2026v41flash} & I+D & - & 6.40 & 1.69 & 0.60 & 12.73 & 1.71 & 0.00\\
& \method{} w/o Evo. (Ours) & I+D & I+D+T & 97.34 & 97.34 & 97.34 & 96.42 & 96.42 & 72.99\\
& \method{} (Ours) & I+D & I+D+T & \textbf{99.52} & \textbf{99.28} & \textbf{98.19} & \textbf{100.00} & \textbf{100.00} & \textbf{99.81}\\
\bottomrule
\end{tabular*}
\end{table*}

\subsection{Species Identification Generalization (RQ2)}
\label{sec:id-ood}

To evaluate generalization in species identification, we compare \method on seen and unseen queries with the score-based methods that can identify unseen species, i.e., CLIBD~\cite{gong2025clibd,gharaee2024bioscan}, BioCLIP 2~\cite{gu2025bioclip2}, and BioCLIP 2.5~\cite{imageomics2026bioclip25}, and with the LLM-based methods of \cref{sec:mainexp}.

According to \cref{tab:classification}, we have the following observations.
(1) Almost all baselines show a drop from seen to unseen species, whereas \method improves with DNA and paired queries, reaching unseen-species accuracies of 100.00\% and 99.81\%, respectively.
(2) Progressive evidence reasoning improves generalization to unseen species. For image queries, \method's relative drop in species-level accuracy is 24.47\%, lower than DeepTaxon's~\cite{wang2026deeptaxon_kdd} 38.26\%. Its unseen-species accuracies also exceed DeepTaxon's by 24.12, 22.68, and 12.48 percentage points at the family, genus, and species ranks, respectively.
(3) Although self-improvement uses only training queries, its benefits extend to unseen species. For image queries, the relative drop in species-level accuracy decreases from 67.60\% with the initial harness to 24.47\% after self-improvement. For DNA and paired queries, accuracy initially drops by 26.46\% and 25.02\% from seen to unseen species, respectively. After self-improvement, unseen-species accuracy exceeds seen-species accuracy in both settings. Overall, the harness evolved on training queries transfers to unseen species, so \method can identify new species once their references are added to the library.

\begin{table}[tbp]
\centering
\caption{\textbf{Robustness to incomplete reference evidence (RQ3).} Results of the same evolved harness on paired queries with different reference evidence modalities (\%, $\uparrow$). Seen/Unseen Acc are species-level accuracies. Notation follows \cref{tab:joint-performance}.}
\label{tab:retriever-ablation}
\small
\setlength{\tabcolsep}{3pt}
\begin{tabular*}{\columnwidth}{@{}l@{\extracolsep{\fill}}cccc@{}}
\toprule
\textbf{Evidence} & \textbf{Seen Acc} & \textbf{Unseen Acc} & \textbf{DS} & \textbf{J}\\
\midrule
I+D+T & 98.19 & 99.81 & \textbf{90.25} & \textbf{94.05}\\
I+T   & 73.67 & 55.73 & 69.39 & 71.47\\
D+T   & \textbf{98.43} & \textbf{99.94} & 89.40 & 93.70\\
\bottomrule
\end{tabular*}
\end{table}

\begin{figure*}[tp]
\centering
\includegraphics[width=\textwidth]{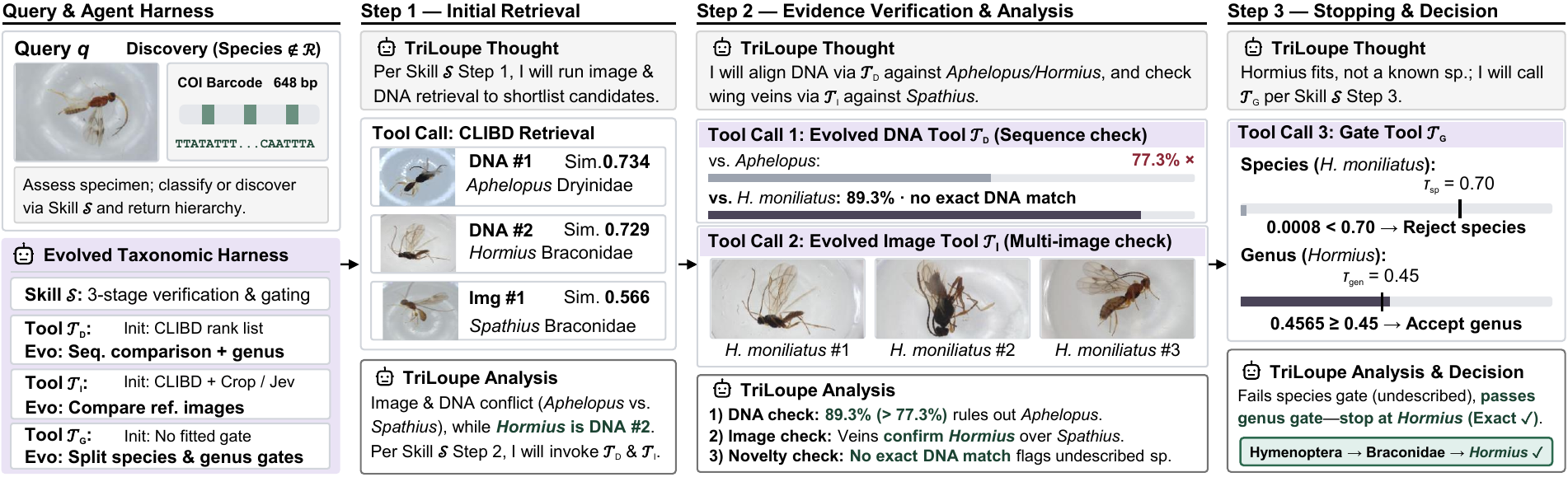}
\caption{\textbf{Case study of evolved tool use (RQ5).} A representative reasoning trace showing how the model uses evolved image and DNA tools to acquire evidence and reach a taxonomic decision.}
\label{fig:cases}
\end{figure*}

\subsection{Robustness to Incomplete Evidence (RQ3)}
\label{sec:ablations}
\label{sec:evidence-ablation}
\label{sec:missing-input}

To evaluate robustness to incomplete reference evidence, we run the same evolved harness on paired queries while removing access to either the DNA or the image reference evidence (I+T and D+T in \cref{tab:retriever-ablation}).

According to \cref{tab:retriever-ablation}, we have the following observations.
(1) Joint performance is more sensitive to missing DNA references than to missing image references. Removing DNA reference evidence reduces $J$ by 22.58 points, to the level of image queries in \cref{tab:joint-performance}, compared with only 0.35 points when image reference evidence is removed.
(2) Missing DNA references affect unseen-species identification more strongly than seen-species identification. The respective accuracy drops are 44.08 and 24.52 percentage points.
(3) Image reference evidence helps balance identification and discovery. Removing it increases seen- and unseen-species accuracy by 0.24 and 0.13 percentage points, respectively, but reduces DS by 0.85 points and $J$ by 0.35 points. Overall, \method remains effective when a reference modality is missing, as it falls back on the remaining evidence, and the complete tri-modal evidence gives the highest $J$. Reasoning over image, DNA, and taxonomic text evidence jointly is thus both robust and the most accurate.

\begin{table}[tbp]
\centering
\caption{\textbf{Ablation of progressive tri-modal evidence reasoning (RQ4).} Results on paired queries (\%, $\uparrow$), with metrics as in \cref{tab:retriever-ablation}.}
\label{tab:evolution-ablation}
\footnotesize\setlength{\tabcolsep}{3pt}
\begin{tabular*}{\columnwidth}{@{}l@{\extracolsep{\fill}}rrrr@{}}
\toprule
\textbf{Variant} & \textbf{Seen Acc} & \textbf{Unseen Acc} & \textbf{DS} & \textbf{J}\\
\midrule
\method & \textbf{98.19} & \textbf{99.81} & \textbf{90.25} & \textbf{94.05}\\
\addlinespace[2pt]
w/o Progressive Tri-Modal & \multirow{2}{*}{98.07} & \multirow{2}{*}{78.24} & \multirow{2}{*}{71.17} & \multirow{2}{*}{82.48}\\
\quad Evidence Reasoning & & & & \\
\bottomrule
\end{tabular*}
\end{table}

\subsection{Ablation Study (RQ4)}
\label{sec:evolution-ablation}

To examine the contribution of progressive tri-modal evidence reasoning, we run taxonomic harness self-improvement from an initial harness without the image and DNA retrieval tools and evaluate the resulting harness on paired queries.
According to \cref{tab:evolution-ablation}, we have the following observations.
(1) The model still identifies seen species without the retrieval tools. It searches the reference barcodes for exact matches of fragments of the query barcode and compares the taxonomic text of the matched specimens, so Seen Acc remains almost unchanged.
(2) This fragment matching is less reliable than retrieval. A matched fragment does not imply that two whole barcodes are similar, and conserved fragments match several species. Unseen Acc and DS therefore drop by 21.57 and 19.08 points, respectively.
(3) As a result, $J$ drops by 11.57 points.
Therefore, reasoning with the image and DNA retrieval tools is essential for identifying unseen species and for discovery.

\subsection{Case Study (RQ5)}
\label{sec:cases}

\looseness=-1 As shown in \cref{fig:cases}, the model first retrieves candidates using image and DNA queries, but the two modalities return different top-ranked candidates. Guided by the evolved skill, it then calls the DNA comparison and multi-reference image comparison tools, finding that both sources of evidence favor \textit{Hormius}. Finally, the model calls the gate tool to assess species- and genus-level assignments separately. The species score falls below its threshold, whereas the genus score meets its threshold. The model therefore returns a taxonomic path ending at \textit{Hormius}, matching the ground truth.

This case shows how taxonomic harness self-improvement extends similarity-based retrieval into evidence verification. Retrieval rankings only identify the candidates worth examining. The evolved tools then examine sequence and morphological evidence more closely, and the evolved skill integrates this evidence into decisions at different ranks, so that the specimen is not assigned to a known species but placed in its genus.

\section{Conclusion}
We presented \method, a self-evolving multimodal agent for hierarchical taxonomic identification and discovery, together with BIOSCAN-Nova, the first multimodal benchmark for this task. In \method, a frozen multimodal model decides through an explicit taxonomic harness of tools and skills. It reasons over image, DNA, and taxonomic text evidence jointly, answers at the most specific rank that the evidence supports, and revises its harness from its own mistakes.
On BIOSCAN-Nova, \method achieves the highest joint identification and discovery score with both image queries and DNA queries, raising it over the strongest baseline from 48.34 to 71.52 and from 62.81 to 93.70, respectively. Its evolved harness also transfers to unseen species and remains effective when a reference modality is missing.
Our study has three limitations. BIOSCAN-Nova covers insects only, taxonomic text is limited to the names of taxa, and self-improvement uses a single multimodal model and a fixed budget.

\section*{LLM Usage Statement}
We used two LLM tools, ChatGPT (OpenAI) and Claude (Anthropic). For writing and editing, they drafted and revised text, which we reviewed and edited. For related work and citations, they helped check and refine our literature review. For code and implementation, a ChatGPT-based coding agent carried out multi-step implementation tasks under our specifications. For experiments, they assisted the analysis of results, while the authors designed and ran all experiments. The figures and the data involved no LLM use, and the research ideas, hypotheses, claims, and conclusions are the authors' own. The authors reviewed and verified all outputs of these tools and take full responsibility for the content of this paper.

{\small
\bibliographystyle{ieeenat_fullname}
\bibliography{main}
}

\clearpage
\appendix
\twocolumn[{%
  \centering
  {\Large
   \textbf{\papertitle}\par
   \vspace{0.5em}
   Supplementary Material\par
   \vspace{1em}}%
}]

\setcounter{table}{0}
\setcounter{figure}{0}
\setcounter{equation}{0}
\setcounter{algorithm}{0}
\renewcommand{\thetable}{S\arabic{table}}
\renewcommand{\thefigure}{S\arabic{figure}}
\renewcommand{\theequation}{S\arabic{equation}}
\renewcommand{\thealgorithm}{S\arabic{algorithm}}
\renewcommand{\theHtable}{supp.\arabic{table}}
\renewcommand{\theHfigure}{supp.\arabic{figure}}
\renewcommand{\theHequation}{supp.\arabic{equation}}
\providecommand{\theHalgorithm}{}
\renewcommand{\theHalgorithm}{supp.\arabic{algorithm}}

\section{Dataset Construction}
\label{sec:data-artifacts}
\label{sec:appendix}

We construct the BIOSCAN-Nova benchmark from the BIOSCAN-5M insect dataset while preserving its official splits. Description-year holdout defines the task candidates, and balanced sampling accommodates query-count budgets while maintaining taxonomic diversity. We describe the training and test task splits, query sampling, reference construction, and discovery targets before summarizing the resulting data.

\subsection{Task Splits}
\label{sec:temporal-split}

We preserve the official BIOSCAN-5M training and test assignments. To balance the size and taxonomic diversity of discovery candidates, we use 2010 as the description-year cutoff, assigning earlier-described species to identification and species described in or after 2010 to discovery. Each species retains the same task assignment across these splits. Task candidates have unique specimen identifiers, complete taxonomies from phylum through species, and nonempty DNA barcodes. The kingdom label is fixed to Animalia. The original source splits are summarized in \cref{tab:official-splits}.

We use a fixed species description-year mapping with records sourced from GBIF (10,580 species), Catalogue of Life (120), and ITIS (12). We match these records to BIOSCAN-5M using scientific names and ancestral taxonomy.
Among the 11,846 official training species, 10,712 have resolved years, while the remaining 1,134 are assigned to identification. The resulting training candidate pools contain 260,581 identification specimens from 11,234 species and 28,622 discovery specimens from 612 species. Candidate counts for training and testing are reported in \cref{tab:temporal-candidates}.

To evaluate identification of species unseen during training, we expand the reference library at test time using the official key\_unseen split and sample unseen-species identification queries from test\_unseen.

\begin{table*}[tp]
\centering
\caption{\textbf{Official BIOSCAN-5M source splits.} Counts refer to original records and nonempty taxonomic labels.}
\label{tab:official-splits}
\small\setlength{\tabcolsep}{7pt}
\begin{tabular*}{\textwidth}{@{\extracolsep{\fill}}lrrrrl@{}}
\toprule
\textbf{Official Split} & \textbf{Specimens} & \textbf{Families} & \textbf{Genera} & \textbf{Species} & \textbf{Role in the Benchmark}\\
\midrule
train & 289,203 & 606 & 4,930 & 11,846 & Training query pools and reference construction\\
val & 14,757 & 350 & 1,704 & 3,378 & Baseline model selection and calibration\\
test & 39,373 & 352 & 1,736 & 3,483 & Seen identification and discovery candidate pools\\
key\_unseen & 36,465 & 64 & 244 & 914 & References appended at test time\\
test\_unseen & 7,887 & 62 & 234 & 880 & Unseen-species identification candidates\\
val\_unseen & 8,819 & 62 & 240 & 903 & Not used for baseline validation sets\\
pretrain & 4,677,756 & 869 & 4,260 & 0 & Unused for task split construction\\
other\_heldout & 76,590 & 188 & 1,566 & 9,862 & Unused\\
\bottomrule
\end{tabular*}
\end{table*}

\begin{table}[tbp]
\centering
\caption{\textbf{Candidates after the description-year rule.} Taxon counts use original nonempty labels.}
\label{tab:temporal-candidates}
\footnotesize\setlength{\tabcolsep}{3pt}
\begin{tabular*}{\columnwidth}{@{\extracolsep{\fill}}p{0.37\columnwidth}rrrr@{}}
\toprule
\textbf{Candidate Pool} & \textbf{Specimens} & \textbf{Families} & \textbf{Genera} & \textbf{Species}\\
\midrule
Identification training candidate pool & 260,581 & 603 & 4,831 & 11,234\\
Discovery training candidate pool & 28,622 & 89 & 237 & 612\\
Identification test candidate pool (Seen) & 37,085 & 350 & 1,695 & 3,297\\
Discovery test candidate pool & 2,288 & 33 & 75 & 186\\
\bottomrule
\end{tabular*}
\end{table}

\subsection{Identification Sampling and Reference Construction}
\label{sec:balanced-sampling}
\label{sec:reference-stages}

We balance identification sampling across families to broaden taxonomic coverage under a limited query budget and prevent specimen-rich families from dominating evaluation. At each step, we select an eligible family with the smallest current sample count, breaking ties uniformly, and then randomly select a species, a DNA group, and a specimen within it. Specimens with identical DNA barcodes form a group, and queries remain group-disjoint from their applicable references.

Identification training queries and the taxonomic reference library are constructed jointly. A query's entire DNA group is excluded from references, while other reference specimens of the same species must remain available. We therefore sample training queries only from species with at least two DNA groups and check at each selection that removing all selected query groups still leaves another group of the species in the reference library. This constraint prevents exact-barcode matching while preserving same-species support for identification.

Of the 603 candidate families, 97 have no species satisfying this condition. We sample 2,000 training queries from all 506 eligible families, with one to five queries per family. These queries cover 1,953 DNA groups and 1,275 species. Excluding all 2,896 specimens in the selected groups leaves 257,685 reference specimens, forming the taxonomic reference library $\mathcal R_{\rm tr}$ used during training. It contains 105,055 DNA groups and all 11,234 identification candidate species, including species from the 97 families unable to supply training queries.

At test time, we add the official key\_unseen references
\begin{equation}
 \mathcal R_{\rm te}=\mathcal R_{\rm tr}\cup\mathcal R_{\rm key}.
\end{equation}
The additional 36,465 specimens contain 12,166 DNA groups and 914 species absent from $\mathcal R_{\rm tr}$. The resulting test-time taxonomic reference library contains 294,150 specimens, 117,221 DNA groups, and 12,148 species. Stage-specific reference use is summarized in \cref{tab:reference-stages}; baseline-specific access is described in \cref{sec:baseline-details}.

Subject to same-species reference support and DNA-group separation, we sample 500 queries each for seen-species and unseen-species testing. Seen-species testing covers 350 families, with one or two queries per family. Unseen-species testing covers 62 families, with three to ten queries per family. All 37,085 seen-species test candidates have species support, and all 880 official unseen test species have references in key\_unseen.

\begin{table}[tbp]
\centering
\caption{\textbf{Taxonomic reference libraries by stage.} $\mathcal R_{\rm tr}$: training references; $\mathcal R_{\rm te}$: test-time references.}
\label{tab:reference-stages}
\footnotesize\setlength{\tabcolsep}{4pt}
\begin{tabular*}{\columnwidth}{@{\extracolsep{\fill}}p{0.60\columnwidth}l@{}}
\toprule
\textbf{Task and Stage} & \textbf{Reference Library}\\
\midrule
Identification training & $\mathcal R_{\rm tr}$\\
Identification seen- / unseen-species testing & $\mathcal R_{\rm te}$\\
Discovery training & $\mathcal R_{\rm tr}$\\
Discovery testing & $\mathcal R_{\rm te}$\\
\bottomrule
\end{tabular*}
\end{table}

\subsection{Discovery Targets and Balanced Sampling}
\label{sec:discovery-targets}

Discovery species are absent from the applicable taxonomic reference library. For each candidate, we identify its closest known ancestor, i.e., the most specific taxon above its species that contains reference species, and use the path from kingdom to that taxon as the ground-truth path. We refer to this taxon as the target taxon of the query. Ground-truth paths for training use $\mathcal R_{\rm tr}$, and those for testing use $\mathcal R_{\rm te}$. They are constructed before query sampling.

Each candidate is assigned to the rank--label unit corresponding to its target taxon. Multiple withheld species may share the same target taxon, so balancing by true species would overrepresent target taxa containing more withheld species. We instead balance these target units to cover the taxonomic placements the model must predict. We prioritize units with the smallest current sample counts and randomly select a species, a DNA group, and a specimen within each unit, as in identification sampling. Both procedures sample without replacement using seed 20260602, independently initialized for each subset, subject to the applicable reference-support and DNA-group constraints.

We select 2,000 discovery training and 500 test queries, covering 188 and 68 target units, respectively. Training targets end at genus for 1,469 queries, family for 517, and order for 14. The corresponding counts are 391, 105, and 4 for testing (\cref{tab:discovery-depths}). These target depths also determine rank-specific evaluation eligibility (\cref{tab:discovery-validity}). For example, genus-target queries have valid genus and upper-rank labels, while family-target queries do not participate in genus-level target evaluation. Original species counts describe biological diversity and are reported separately from the numbers of prediction targets.

\begin{table}[tbp]
\centering
\caption{\textbf{Discovery stopping targets.} Cells report queries / distinct target taxa.}
\label{tab:discovery-depths}
\footnotesize\setlength{\tabcolsep}{6pt}
\begin{tabular*}{\columnwidth}{@{\extracolsep{\fill}}lrr@{}}
\toprule
\textbf{Target Stopping Rank} & \textbf{Train} & \textbf{Test}\\
\midrule
Genus & 1,469 / 138 & 391 / 53\\
Family & 517 / 47 & 105 / 14\\
Order & 14 / 3 & 4 / 1\\
\midrule
Total & 2,000 / 188 & 500 / 68\\
\bottomrule
\end{tabular*}
\end{table}

\begin{table}[tbp]
\centering
\caption{\textbf{Discovery rank eligibility.} Counts are the denominators for rank-specific evaluation.}
\label{tab:discovery-validity}
\footnotesize\setlength{\tabcolsep}{6pt}
\begin{tabular*}{\columnwidth}{@{\extracolsep{\fill}}lrr@{}}
\toprule
\textbf{Evaluation Rank} & \textbf{Train} & \textbf{Test}\\
\midrule
Kingdom & 2,000 & 500\\
Phylum & 2,000 & 500\\
Class & 2,000 & 500\\
Order & 2,000 & 500\\
Family & 1,986 & 496\\
Genus & 1,469 & 391\\
Species & 0 & 0\\
\bottomrule
\end{tabular*}
\end{table}

\subsection{Dataset Summary}

The final data comprise identification and discovery training query sets of 2,000 queries each, and seen-species identification, unseen-species identification, and discovery test sets of 500 queries each. Training uses $\mathcal R_{\rm tr}$, while testing uses $\mathcal R_{\rm te}$.

\Cref{tab:dataset-summary} reports the allocation of official source splits to queries, references, and unused specimens. \Cref{tab:final-manifests} summarizes their family, genus, and species coverage. Ident.\ and Disc.\ denote identification and discovery. Taxon counts describe the original specimen lineages, rather than the truncated discovery target paths. At the family, genus, and species ranks, macro averaging uses the same set of 414 ground-truth species for seen queries and 190 for unseen queries.

\begin{table}[tbp]
\centering
\caption{\textbf{Allocation of BIOSCAN-5M source splits.} Ident./Disc.\ count identification/discovery queries. Ref.\ counts reference specimens. Unused specimens are not selected for the standard query sets or reference libraries.}
\label{tab:dataset-summary}
\small
\setlength{\tabcolsep}{3pt}
\begin{tabular*}{\columnwidth}{@{\extracolsep{\fill}}lrlr@{}}
\toprule
\textbf{Source} & \textbf{Original Count} & \textbf{Role} & \textbf{Count}\\
\midrule
\multirow{4}{*}{train} & \multirow{4}{*}{289,203} & Ident. & 2,000\\
 & & Disc. & 2,000\\
 & & Ref. & 257,685\\
 & & Unused & 27,518\\
\midrule
\multirow{3}{*}{test} & \multirow{3}{*}{39,373} & Ident. & 500\\
 & & Disc. & 500\\
 & & Unused & 38,373\\
\midrule
key\_unseen & 36,465 & Ref. & 36,465\\
\midrule
\multirow{2}{*}{test\_unseen} & \multirow{2}{*}{7,887} & Ident. & 500\\
 & & Unused & 7,387\\
\bottomrule
\end{tabular*}
\end{table}

\begin{table}[tbp]
\centering
\caption{\textbf{BIOSCAN-Nova subsets and taxonomic reference libraries.} Taxon counts describe the original specimen lineages, rather than the truncated discovery target paths.}
\label{tab:final-manifests}
\footnotesize\setlength{\tabcolsep}{2.5pt}
\begin{tabular*}{\columnwidth}{@{\extracolsep{\fill}}p{0.40\columnwidth}rrrr@{}}
\toprule
\textbf{Subset / Library} & \textbf{Specimens} & \textbf{Families} & \textbf{Genera} & \textbf{Species}\\
\midrule
Identification training queries & 2,000 & 506 & 1,022 & 1,275\\
Discovery training queries & 2,000 & 89 & 228 & 520\\
Identification test queries (Seen) & 500 & 350 & 394 & 414\\
Identification test queries (Unseen) & 500 & 62 & 131 & 190\\
Discovery test queries & 500 & 33 & 72 & 131\\
\midrule
Identification test candidate pool (Seen) & 37,085 & 350 & 1,695 & 3,297\\
$\mathcal R_{\rm tr}$ & 257,685 & 603 & 4,831 & 11,234\\
$\mathcal R_{\rm te}$ & 294,150 & 603 & 4,844 & 12,148\\
\bottomrule
\end{tabular*}
\end{table}

\section{Evaluation Metrics and Baseline Implementations}

\subsection{Metric Computation}
\label{sec:metric-details}
\label{sec:identification-scoring}
\label{sec:discovery-scoring}

All metrics are computed from final predictions rather than intermediate reasoning or retrieval results and are reported as percentages. Let $v_q\in\{0,1\}$ indicate whether the final output for query $q$ is valid. Invalid outputs remain in the corresponding evaluation denominators and receive zero credit.

Identification accuracy, Discovery Abstention, and Exact Hierarchy Accuracy follow prior work. Reporting Top-1 accuracy at taxonomic ranks for seen and unseen species follows BIOSCAN-5M and CLIBD~\cite{gharaee2024bioscan,gong2025clibd}. When every discovery query has a valid output, Discovery Abstention is the complement of the out-of-distribution false positive rate at the same decision threshold~\cite{liu2020energy,sun2022knn,ming2022mcm}. Here, a false positive is a discovery query accepted as a known species. Invalid outputs receive no DA credit. Exact Hierarchy Accuracy applies the correctness criterion of hierarchical novelty detection~\cite{lee2018hierarchical,pyakurel2024ehnd,wallin2025prohoc} to taxonomic paths. Hierarchical Prefix Accuracy and the Discovery Score are introduced in this work. Hierarchical Prefix Accuracy is a rank-wise counterpart of hierarchical precision and full-path accuracy in hierarchical classification~\cite{silla2011survey,park2025visually} for paths that end at different ranks. The joint score follows the harmonic-mean convention for two competing accuracies~\cite{xian2017zero,lee2018hierarchical,gharaee2024bioscan}.

\paragraph{Identification accuracy.}
For rank $r$, true-species macro-averaged Top-1 accuracy is defined as
\begin{equation}
    A_r=\frac{100}{|\mathcal C_{\mathrm{sp}}|}
    \sum_{s\in\mathcal C_{\mathrm{sp}}}
    \frac{\sum_{q\in\mathcal Q_s}
    v_q\,\mathbb I[\hat y_r(q)=y_r(q)]}
    {|\mathcal Q_s|},
\label{eq:macro}
\end{equation}
where $\mathcal C_{\mathrm{sp}}$ is the set of ground-truth species in the evaluated query set, $\mathcal Q_s$ contains queries of species $s$, and $y_r(q)$ and $\hat y_r(q)$ are the ground-truth and predicted labels at rank $r$. At the family, genus, and species ranks, correctness is assessed at the corresponding rank, while averaging always uses ground-truth species as the grouping units. Thus, the averaging groups do not change with $r$. A prediction receives credit only when the output is valid ($v_q=1$) and matches the ground-truth label; missing labels and invalid outputs count as errors.

Seen- and unseen-species identification queries are evaluated separately. The species-level accuracy used in joint evaluation, $A_{\mathrm{seen}}$, is computed exclusively over seen-species queries. Unseen-species results are reported independently and do not contribute to the joint score.

\paragraph{Discovery targets.}
Let $\mathcal{Q}_D$ denote the discovery query set. Each query has a ground-truth path specifying both its taxonomic labels and its most specific supported rank. Kingdom is fixed to Animalia and contributes to path agreement. Unsupported ranks are left empty.

Let $a_q\in\{0,1\}$ indicate that the final output omits a species assignment. Hierarchical discovery credit requires both a valid output and the absence of a species assignment, represented by $v_q a_q$. Without the second requirement, assigning the nearest known species would earn credit at every rank that this species shares with the query, although the specimen is not recognized as undescribed.

\paragraph{Discovery Abstention.}
Discovery Abstention measures the fraction of all discovery queries whose outputs are valid and omit a species assignment, regardless of higher-rank placement accuracy:
\begin{equation}
    \mathrm{DA}
    =\frac{100}{|\mathcal{Q}_D|}
    \sum_{q\in\mathcal{Q}_D}v_q a_q.
\label{eq:da}
\end{equation}

\paragraph{Exact Hierarchy Accuracy.}
Let $e_q\in\{0,1\}$ indicate that the predicted taxonomic path exactly matches the ground-truth path. Exact matching requires agreement in all of its labels and in the rank at which it ends, with unsupported ranks left empty. Exact Hierarchy Accuracy is
\begin{equation}
    \mathrm{EH\,Acc}
    =\frac{100}{|\mathcal{Q}_D|}
    \sum_{q\in\mathcal{Q}_D}v_q a_q e_q.
\label{eq:exact-hierarchy}
\end{equation}

\paragraph{Hierarchical Prefix Accuracy.}
For rank $r$, let $\mathcal{Q}_{D,r}\subseteq\mathcal{Q}_D$ contain queries whose ground-truth paths extend to that rank. Let $p_{q,r}\in\{0,1\}$ indicate that the predicted labels match every ground-truth label from kingdom through $r$. A missing or incorrect label within this prefix gives $p_{q,r}=0$. Rank-wise Hierarchical Prefix Accuracy is
\begin{equation}
    \mathrm{HPA}_r
    =\frac{100}{|\mathcal{Q}_{D,r}|}
    \sum_{q\in\mathcal{Q}_{D,r}}v_q a_q p_{q,r}.
\label{eq:hpa}
\end{equation}
Its denominator includes all queries eligible at rank $r$, rather than only those to which no species is assigned. Rank eligibility follows \cref{tab:discovery-validity}.

Mean HPA averages the five evaluated ranks
\begin{equation}
    \overline{\mathrm{HPA}}
    =\frac{1}{5}
    \sum_{r\in\mathcal{L}_D}\mathrm{HPA}_r,
\label{eq:mean-hpa}
\end{equation}
where $\mathcal{L}_D=\{\text{phylum},\text{class},
\text{order},\text{family},\text{genus}\}$.
Kingdom is checked within each prefix but is not included as a separate term in this average.

\paragraph{Discovery and joint scores.}
Discovery Score $\mathrm{DS}$ assigns equal weight to DA, Exact Hierarchy Accuracy, and the five rank-wise HPA values:
\begin{equation}
\mathrm{DS}=\frac{\mathrm{DA}+\mathrm{EH\,Acc}+\sum_{r\in\mathcal L_D}\mathrm{HPA}_r}{7}.
\label{eq:supp-discovery}
\end{equation} DA measures species-level abstention, Exact Hierarchy Accuracy measures exact path agreement, and rank-wise HPA measures prefix correctness at different taxonomic ranks. This seven-component average applies to evaluation sets with eligible queries at all five ranks.

The joint score $J$ is the harmonic mean of Seen Acc ($A_{\mathrm{seen}}$) and Discovery Score:
\begin{equation}
J=\frac{2A_{\mathrm{seen}}\mathrm{DS}}{A_{\mathrm{seen}}+\mathrm{DS}}.
\label{eq:supp-joint}
\end{equation} It uses seen queries because every compared method can identify seen species, whereas methods with a fixed label set cannot identify unseen species. Both components use the same percentage scale. If both components are zero, $J$ is defined as zero. If either component is zero and the other is positive, the harmonic mean also gives zero.

Rejection-only methods report DA, while unsupported hierarchical metrics and scores requiring those metrics are marked by a dash. Methods restricted to seen species are evaluated against the same ground-truth paths as other methods.

\subsection{Baseline Data Roles and Implementations}
\label{sec:baseline-details}

\paragraph{Baseline backbones and inputs.}
CLIBD-based baselines use the frozen BIOSCAN-5M image--DNA--text model with its native preprocessing and final 768-dimensional representations~\cite{gong2025clibd}. Image and DNA features are evaluated separately on the same specimen sets. Features are L2-normalized except for E-HND, whose input scaling is specified below. CLIBD retrieval performs exact cosine nearest-neighbor search without rejection. The out-of-distribution and hierarchical baselines were proposed for images and are applied here to frozen CLIBD image or DNA features. MCM is training-free with a fixed seen-species vocabulary, and HSC's climbing rule is applied here to undescribed species. BioCLIP uses its native pretrained encoders. The LLM-based baselines, DeepTaxon and Zero-shot, are specified separately below.

\paragraph{Query and evidence notation.}
Throughout the supplementary material, I, D, and T denote image, DNA, and taxonomic text, respectively; I+D denotes a paired image--DNA query. The Query column specifies the query input, and the Evidence column specifies the available reference evidence modalities. Candidate text prototypes count as text evidence, whereas labels used only to transfer a nearest neighbor's class do not.

\paragraph{Validation-set construction.}
To support baseline model selection, hyperparameter tuning, and threshold calibration, we apply the same description-year rule as in \cref{sec:temporal-split} to the official BIOSCAN-5M validation split and retain all 13,254 identification specimens as the identification validation pool. Methods requiring identification validation use either this complete pool or its model-selection and calibration subsets, as specified below. For discovery validation, we sample 500 queries using the balanced sampling procedure in \cref{sec:discovery-targets}. These queries use $\mathcal R_{\rm tr}$, remain DNA-group-disjoint from references, and are used only to select the number of neighbors $k$ for Deep kNN. Baseline validation data are separate from the training and test query sets.

\paragraph{Supervision and validation.}
The supervised training pool for the parametric score-based baselines comprises $\mathcal R_{\rm tr}$ and the 2,000 identification training queries, totaling 259,685 specimens and 11,234 seen species.

We split the identification validation pool, $V_{\rm all}$, by complete DNA-barcode groups into 8,254 model-selection specimens ($V_{\rm model}$) and 5,000 calibration specimens ($V_{\rm cal}$), using seed 42. The two subsets share no DNA groups. MSP, Energy, ViM, and HSC reuse the same affine species classifier $\ell(f)=Wf+b$, selected on $V_{\rm model}$ by species-macro accuracy, then lower negative log-likelihood (NLL), earlier epoch, and smaller learning rate. HSC temperature is fitted on the same model-selection subset. ProHOC and E-HND instead perform model or hyperparameter selection on the full $V_{\rm all}$. Validation specimens are excluded from classifier training and are used only for model selection and calibration. All parametric heads use seed 42 and batch size 512, with image and DNA models selected independently. The shared affine head uses AdamW with weight decay 0.01, learning rates in $\{0.001,0.003,0.01\}$, and cosine decay for at most 200 epochs; training stops after 20 unimproved epochs, but not before epoch 50. ProHOC uses SGD with momentum 0.9, weight decay $10^{-4}$, learning rates in $\{0.003,0.01,0.03\}$, and cosine decay over 300 epochs. Its checkpoints are selected by micro Top-1 on $V_{\rm all}$, followed by lower NLL, simpler architecture, earlier epoch, and smaller learning rate. E-HND uses SGD with momentum 0.9, weight decay 0.01, and the same learning-rate grid as ProHOC; its remaining optimization and selection settings are specified below.

\paragraph{Shared binary calibration.}
MSP, Energy, ViM, MCM, and Deep kNN orient scores toward known species and use the same 5,000 seen-species specimens in $V_{\rm cal}$. For each method and modality, the threshold is the 251st smallest calibration score; scores at or above it are accepted, and lower scores abstain from assigning a species. Including ties retains at least 95\% of calibration specimens, and actual test retention is measured separately. Accepted predictions provide the species and its ancestors; rejection provides no higher-rank placement and receives zero identification credit at all three ranks. HSC uses a separate hierarchical-correctness calibration objective.

\paragraph{Reference support and nearest-neighbor identification.}
For seen- and unseen-species identification, CLIBD retrieval and BioCLIP use the same test-time reference support: CLIBD searches 294,150 reference specimens, and BioCLIP scores text prototypes for their 12,148 species. DeepTaxon uses the same references. The threshold-based rejection and hierarchical prediction baselines fix support to 11,234 seen species through the corresponding heads, trees, text concepts, or seen-species banks, and evaluate seen-species identification and discovery. Reference expansion directly adds candidates to retrieval-based systems, while parametric classifiers require new class parameters or re-estimation to predict added species. All methods are scored against the common $\mathcal R_{\rm te}$ discovery targets.

CLIBD identification uses exact cosine nearest-neighbor search for image queries against image references, DNA queries against DNA references, and image queries against DNA references. The closest reference supplies one species path, from which all upper-rank predictions are obtained. Equal nearest-neighbor scores are resolved by reference order.

\paragraph{MSP, Energy, and ViM.}
MSP~\cite{hendrycks2017baseline}, scoring-only Energy~\cite{liu2020energy} (without out-of-distribution fine-tuning), and ViM~\cite{wang2022vim} all evaluate the shared affine classifier (learning rate 0.003; image/DNA checkpoints at epochs 59/32) at temperature one. For ViM, the feature origin, scaling factor, 512-dimensional principal subspace, and 256-dimensional residual basis are estimated from 200,000 training specimens sampled uniformly with seed 42. All three methods retain classifier bias, predict its argmax species on acceptance, and use no discovery validation.

\paragraph{Deep kNN and MCM.}
Deep kNN~\cite{sun2022knn} scores each query by the negative Euclidean distance to its $k$th nearest normalized same-modality seen reference and assigns the top neighbor's species on acceptance. For both modalities, sweeping $k\in\{1,10,20,50,100,200,500,1000,3000,5000\}$ to minimize false seen-species acceptances on the 500 discovery-validation queries under the 95\% retention constraint on $V_{\rm cal}$ (breaking ties toward smaller $k$) selects $k=1$.

MCM~\cite{ming2022mcm} computes cosine similarities between each L2-normalized image or DNA embedding $v(x)$ and L2-normalized CLIBD text prototypes $t_c$ for the 11,234 seen species. Text prototypes use CLIBD's native 20-token order--family--genus--species representation. Each query is scored by its maximum softmax probability at temperature $\tau=1$:
\begin{equation}
 S_{\mathrm{MCM}}(x)=\max_c
 \frac{\exp(\cos(v(x),t_c)/\tau)}
 {\sum_j\exp(\cos(v(x),t_j)/\tau)}.
\label{eq:mcm-score}
\end{equation}
The shared binary calibration rule thresholds $S_{\mathrm{MCM}}$. Accepted queries are assigned the species of maximum cosine similarity. No discovery-validation tuning is used.

\paragraph{BioCLIP zero-shot identification.}
BioCLIP 2~\cite{gu2025bioclip2} uses its own ViT-L/14 encoders with 768-dimensional alignment; BioCLIP 2.5 Huge~\cite{imageomics2026bioclip25} uses ViT-H/14 and 1,024 dimensions. Both retain native 224-pixel preprocessing. Each species prototype averages the 81 official prompts, normalizing each text vector before averaging and the resulting prototype afterward. Taxonomic names run from kingdom through the species epithet without repeating the genus. Inference takes the species of maximum image--text cosine similarity and returns its ancestor path, without rejection. Encoding uses BF16 mixed precision with FP32 normalization and prototype averaging; all pretrained parameters remain frozen.

\paragraph{HSC.}
HSC (Climbing)~\cite{goren2024hsc} reuses the shared affine classifier with temperature calibrated by species NLL on $V_{\rm model}$, aggregates descendant species probabilities at internal nodes, and calibrates its global climbing threshold on $V_{\rm cal}$ at target hierarchical correctness level $a$ (targeting hierarchical correctness, defined as predicting the true species or one of its ancestors, rather than seen-species acceptance). Following the official recommended setting, we fix $a=0.95$ in advance for image queries. DNA queries use $a=0.995$: on DNA, 4,959 of the 5,000 calibration leaves are already top-1 correct with critical value zero, yielding a zero threshold and zero discovery abstention at both $a=0.95$ and $a=0.99$, while raising $a$ to $0.995$ produces a positive threshold and enables hierarchical abstention.

\paragraph{ProHOC.}
Following ProHOC~\cite{wallin2025prohoc}, we train multi-depth classification heads on frozen CLIBD features after contracting unary nodes and padding shallow leaves (yielding compressed depths that do not correspond to biological ranks). At each tree depth containing more than one class, we compare a linear head against a four-layer MLP (three 512-unit ReLU hidden layers), while single-class depths output probability one; all selected multiclass heads are MLPs at learning rate 0.03. Node assignment follows ProHOC's EntCompProb scoring and minimum expected unit-edge tree distance rule without threshold calibration. Evaluation uses the original taxonomic lineage associated with the predicted node, rather than interpreting compressed tree depths as biological ranks.

\paragraph{E-HND.}
E-HND~\cite{pyakurel2024ehnd} predicts 11,234 known leaves and 5,487 internal-node Novel classes (using softplus evidence), trained with its evidential KL and leave-one-out (LOO) subtree objective with total LOO weight one. Image features receive no additional L2 normalization; DNA features retain their native output scaled by the training-pool mean image-to-DNA feature norm ratio ($\approx 1254.727$). We sweep Dirichlet target concentration parameters $(\beta_1,\beta_2)\in\{(65,20),(40,5),(30,5),(20,5)\}$ with plateau decay factor 0.7, patience zero, and relative threshold 0.02, stopping after 20 decays or at 1,000 epochs.

On $V_{\rm all}$, checkpoints, $(\beta_1,\beta_2)$, and integer Novel bias in $[-100,99]$ jointly maximize $2KN/(K+N)$, where $K$ is known-species macro accuracy and $N$ is macro accuracy over simulated-novel parent taxa (breaking bias ties downward). Both modalities select $(65,20)$ and learning rate 0.03, with image/DNA checkpoints at epochs 3/9 and Novel biases 27/30. Without this bias (bias zero), the same checkpoints obtain 49.28\%/71.74\% species accuracy and zero discovery abstention, reflecting the validation-selected operating point.

\paragraph{DeepTaxon with CLIBD retrieval.}
We replace DeepTaxon's original LAION OpenCLIP ViT-H/14 retrieval with frozen CLIBD image retrieval~\cite{wang2026deeptaxon_kdd} to match the visual backbone of the CLIBD-based retrieval comparisons. Exact cosine search over the test-time taxonomic reference library $\mathcal R_{\rm te}$ retrieves 10,000 images, from which the first 16 distinct candidate species and up to four exemplar images per species are retained without repetition or padding. The same classification prompt is used across seen, unseen, and discovery queries, containing the query image, reference images, and candidate taxonomy. Query labels and task identities are not supplied, and identification queries remain in evaluation when their true species is absent from the retrieved candidates. Following DeepTaxon's supervised fine-tuning stage~\cite{wang2026deeptaxon_kdd}, we evaluate Qwen2.5-VL-7B-Instruct fine-tuned with single-epoch LoRA (rank 128, $\alpha=256$, dropout 0; effective batch size 256; learning rate $10^{-4}$ with cosine decay and 0.1 warmup) on 20,000 examples drawn from the official training split (18,056 identification and 1,944 discovery), with reference evidence drawn exclusively from training-split identification specimens. We evaluate image inputs across the 1,500 standard test queries with temperature zero, repetition penalty 1.1, and a limit of 8,092 generated tokens. CLIBD candidate Recall@16 is 95.77\% on seen-species and 96.37\% on unseen-species queries under true-species macro averaging. Although the prompt permits abstaining when evidence is insufficient (yielding 13.00\% DA), DeepTaxon does not predict higher-rank discovery placements, so unsupported placement metrics are marked by a dash.

\paragraph{Zero-shot.}
Zero-shot uses the frozen DeepSeek-V4.1-Flash model~\cite{deepseek2026v41flash}. It follows the same hierarchical taxonomic identification and discovery task requirements and JSON output format as \method, without explicitly loading the classification skill.

\paragraph{Supervision and comparison scope.}
Each method retains its training objective. Final identification accuracy at the family, genus, and species ranks uses the true-species macro averaging defined in \cref{eq:macro}. Method-specific model-selection and calibration criteria are retained as described above and are distinct from this final reporting metric. Among identification queries, Seen and Unseen indicate whether the true species is represented in the training reference library before its test-time expansion. This distinction does not guarantee absence from encoder pretraining, which includes BIOSCAN-5M for both CLIBD and BioCLIP. Baseline model selection and calibration use the validation data specified above.

\subsection{Threshold-Based Rejection Baselines}
\label{sec:threshold-results}

This section reports Energy~\cite{liu2020energy} and ViM~\cite{wang2022vim}, two additional threshold-based rejection baselines whose numerical results are omitted from main Table~2. Both methods obtain lower seen-species identification accuracy and Discovery Abstention than MSP for image and DNA queries, so their results are presented here. \Cref{tab:threshold-results} reports their performance on 500 seen-species identification queries and 500 discovery queries. Both methods use the shared affine classifier and binary calibration procedure described in \cref{sec:baseline-details}.

\begin{table}[tbp]
\centering
\caption{\textbf{Additional threshold-based rejection baselines.} Seen Acc is species-level macro-averaged Top-1 accuracy on seen queries, and DA is Discovery Abstention (\%, $\uparrow$). I/D denote image/DNA queries; a dash denotes no reference evidence.}
\label{tab:threshold-results}
\footnotesize\setlength{\tabcolsep}{3pt}
\begin{tabular*}{\columnwidth}{@{}l@{\extracolsep{\fill}}cccc@{}}
\toprule
\textbf{Method} & \textbf{Query} & \textbf{Evidence} & \textbf{Seen Acc} & \textbf{DA}\\
\midrule
Energy~\cite{liu2020energy} & I & - & 80.80 & 44.00\\
Energy~\cite{liu2020energy} & D & - & 80.92 & 93.20\\
ViM~\cite{wang2022vim} & I & - & 71.26 & 44.60\\
ViM~\cite{wang2022vim} & D & - & 73.91 & 95.00\\
\bottomrule
\end{tabular*}
\end{table}

\subsection{Rank-wise Hierarchical Prefix Accuracy}
\label{sec:rank-wise-hpa}

\Cref{tab:rank-wise-hpa} reports HPA at each evaluated taxonomic rank for all evaluated methods that support hierarchical discovery placement. Values follow the prefix-matching definition in \cref{eq:hpa}. The eligible query counts are 500 for phylum, class, and order, 496 for family, and 391 for genus. Kingdom is checked within each prefix but is not scored separately.

Of the 391 discovery queries with valid genus-level targets, 44 queries spanning five genera obtain genus-level reference support only from the test-time addition of \texttt{key\_unseen}. These targets are absent from the fixed training-species support used by the hierarchical baselines, which limits their attainable genus-level placement accuracy on the full discovery test set.

\begin{table*}[tp]
\centering
\caption{\textbf{Rank-wise Hierarchical Prefix Accuracy.} HPA on discovery queries (\%, $\uparrow$). Bold/underline mark the best/second-best values per rank across the table. I/D denote image/DNA queries, and I+D denotes paired queries. \textit{w/o Evo.} denotes the initial taxonomic harness. $^{\dagger}$Zero-shot uses frozen DeepSeek-V4.1-Flash with the same hierarchical taxonomic identification and discovery task requirements and JSON output format as \method, without explicitly loading the classification skill.}
\label{tab:rank-wise-hpa}
\small\setlength{\tabcolsep}{4pt}
\begin{tabular*}{\textwidth}{@{}ll@{\extracolsep{\fill}}cccccc@{}}
\toprule
\textbf{Type} & \textbf{Method} & \textbf{Query} & $\mathbf{HPA}_{\mathbf{phylum}}$ & $\mathbf{HPA}_{\mathbf{class}}$ & $\mathbf{HPA}_{\mathbf{order}}$ & $\mathbf{HPA}_{\mathbf{family}}$ & $\mathbf{HPA}_{\mathbf{genus}}$\\
\midrule
\multirow{6}{*}{\shortstack[l]{Score-Based\\Methods}} & E-HND~\cite{pyakurel2024ehnd} & I & 94.00 & 94.00 & 93.00 & 70.16 & 12.02\\
 & HSC (Climbing)~\cite{goren2024hsc} & I & 49.80 & 49.80 & 46.40 & 26.61 & 8.18\\
 & ProHOC~\cite{wallin2025prohoc} & I & 89.40 & 89.40 & 87.60 & 55.85 & 13.30\\
\cmidrule(l){2-8}
 & E-HND~\cite{pyakurel2024ehnd} & D & \underline{98.80} & \underline{98.80} & 97.80 & 68.15 & 14.32\\
 & HSC (Climbing)~\cite{goren2024hsc} & D & 53.20 & 52.40 & 48.60 & 34.07 & 10.74\\
 & ProHOC~\cite{wallin2025prohoc} & D & 97.60 & 97.60 & 95.40 & 62.70 & 23.79\\
\midrule
\multirow{9}{*}{\shortstack[l]{LLM-Based\\Methods}} & Zero-shot$^{\dagger}$~\cite{deepseek2026v41flash} & I & 63.20 & 60.60 & 47.20 & 15.32 & 0.26\\
 & \method{} w/o Evo. (Ours) & I & 34.60 & 34.60 & 34.40 & 31.65 & 20.20\\
 & \method{} (Ours) & I & 81.00 & 81.00 & 80.40 & 74.80 & 49.10\\
\cmidrule(l){2-8}
 & Zero-shot$^{\dagger}$~\cite{deepseek2026v41flash} & D & 2.60 & 2.60 & 1.00 & 0.00 & 0.00\\
 & \method{} w/o Evo. (Ours) & D & 83.60 & 83.60 & 83.20 & 77.42 & 59.85\\
 & \method{} (Ours) & D & \textbf{99.20} & \textbf{99.20} & \underline{98.00} & \underline{90.73} & \underline{78.26}\\
\cmidrule(l){2-8}
 & Zero-shot$^{\dagger}$~\cite{deepseek2026v41flash} & I+D & 6.00 & 6.00 & 4.80 & 1.81 & 0.00\\
 & \method{} w/o Evo. (Ours) & I+D & 66.60 & 66.60 & 66.20 & 61.49 & 47.06\\
 & \method{} (Ours) & I+D & \textbf{99.20} & \textbf{99.20} & \textbf{98.80} & \textbf{92.74} & \textbf{79.80}\\
\bottomrule
\end{tabular*}
\end{table*}

Family and genus HPA measure whether a species absent from the reference library can still be placed within a correct known family or genus. This narrows its taxonomic position without assigning it to a known species. For paired queries, self-improvement raises family HPA from 61.49\% to 92.74\% and genus HPA from 47.06\% to 79.80\%. These values are computed over queries eligible at the respective ranks. Credit requires a valid output that omits the species name and correctly predicts the entire taxonomic prefix through the evaluated rank; a correct family or genus name alone is insufficient.

\begin{figure*}[tp]
\centering
\includegraphics[width=\textwidth]{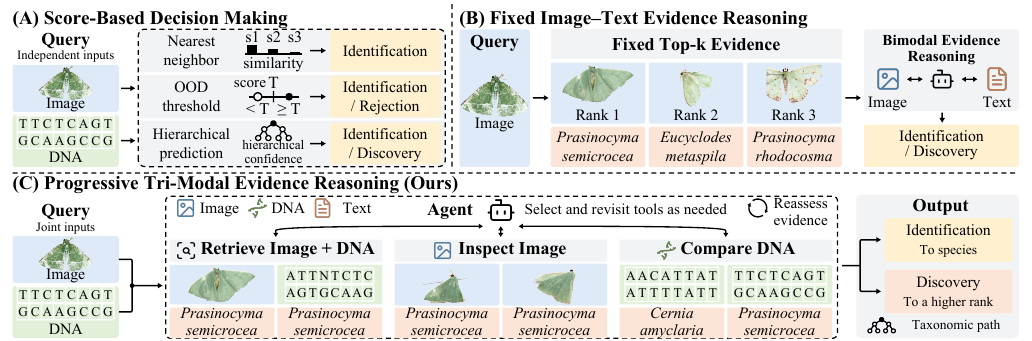}
\caption{\textbf{Taxonomic decision paradigms.} \textbf{(A)} Score-based decisions. \textbf{(B)} Reasoning over a fixed group of retrieved image--text references. \textbf{(C)} \method interleaves reasoning with the acquisition of image and DNA evidence, and taxonomic text accompanies every returned reference.}
\label{fig:paradigms}
\end{figure*}

\section{TriLoupe Details and Extended Analyses}

\Cref{fig:paradigms} compares \method with score-based decisions and reasoning over a fixed group of image--text references.

\subsection{Initial Taxonomic Tools}
\label{sec:tool-details}

We initialize image and DNA retrieval tools based on CLIBD~\cite{gong2025clibd} to provide access to the tri-modal evidence database built on the applicable taxonomic reference library $\mathcal{R}$. A frozen Jev decision tool~\cite{jevany2026} is also available for queries with an image. An image cropping tool supports inspection of local morphology. Specimen identifiers associate reference images, DNA barcodes, and their taxonomic labels, and reference specimens are organized by species. Self-improvement uses $\mathcal R_{\rm tr}$, and testing uses the expanded $\mathcal R_{\rm te}$.

\paragraph{Reference encoding and candidate ranking.}
For modality $m\in\{I,D\}$, the corresponding frozen CLIBD encoder $f_m$ extracts features from the query and reference specimens. The cosine similarity between query $q$ and reference specimen $b$ is
\begin{equation}
 s_m(q,b)=\frac{f_m(x_q^m)^\top f_m(x_b^m)}{\|f_m(x_q^m)\|_2\|f_m(x_b^m)\|_2},
\end{equation}
where $x_q^m$ and $x_b^m$ denote their inputs in modality $m$. Reference features are precomputed and reused during task execution. Each candidate species $c$ receives the maximum similarity among its reference specimens,
\begin{equation}
 S_m(q,c)=\max_{b\in\mathcal R:\,y_s(b)=c}s_m(q,b),
\end{equation}
where $y_s(b)$ is the species label of reference specimen $b$. The retrieval tool ranks candidate species in descending score order, with each species appearing once. This is equivalent to sorting reference specimens by similarity and retaining the first occurrence of each species.

\paragraph{Candidate return and reference access.}
Each retrieval tool returns the path to a complete candidate-ranking file. Each candidate record contains its rank, similarity, taxonomic labels from kingdom to species, and a \texttt{species\_dir} linking to its reference evidence. The model can progressively read the ranking and inspect reference images and DNA barcodes in the corresponding species directory. Access is not restricted to the initially read candidates or to the single reference specimen producing the maximum similarity.

Taxonomic labels associate image and DNA evidence with specific species and identify the genus, family, and other higher taxa shared by competing candidates. They therefore support both species-level comparisons and higher-rank taxonomic decisions.

\paragraph{Image cropping.}
The cropping tool allows the model to inspect local morphology in query or reference images. The model specifies an image path, a bounding box $[left,top,right,bottom]$ in normalized coordinates, and a scale factor. The tool crops the specified region and resizes it using bicubic interpolation. The model then reads the returned image to compare local traits such as wing venation, antennae, body shape, or markings. This operation crops and rescales existing image content without generating new visual content.

\paragraph{Jev decision tool.}
For queries with an image, tools can access precomputed outputs from a frozen Jev decision model~\cite{jevany2026}. Jev compares the query image with reference images from two candidate species and determines whether the query belongs to candidate A, candidate B, or neither. Jev only compares the supplied candidates and does not predict a taxonomic path. Its comparison accuracy cannot directly measure species identification or discovery performance, so it serves only as a source of auxiliary visual evidence for TriLoupe.

To train this image comparison capability, we select 289,203 specimens with species labels from the official BIOSCAN-5M \texttt{train} split, covering 11,846 species. These specimens supply both query images and candidate reference images. We compute cosine similarities using frozen CLIBD image features and rank candidate species by the maximum similarity among their reference images. For each candidate species, we select up to eight reference images most similar to the query, excluding the query specimen itself.

Using these candidates and reference images, we construct one matching question for each of the 285,447 queries that retain same-species reference images after self-exclusion. The two candidates are the query's true species and the most similar other species. The correct label is \texttt{A} or \texttt{B}, according to which candidate is the true species. When the true species is absent from the top two retrieved species, we additionally construct a rejection question using those two candidates. Its label is \texttt{unknown}, indicating that neither candidate matches. This yields 285,447 matching questions and 15,502 rejection questions, for a total pool of 300,949 training questions.

To control training cost, we shuffle query specimens using random seed 0 and select queries under a budget of approximately 20\% of the total question pool. We retain all comparison questions associated with each selected query. The resulting training set contains 60,190 comparison questions: 57,122 matching questions and 3,068 rejection questions.

Each question interleaves the query image, candidate A's taxonomic labels and reference images, and candidate B's taxonomic labels and reference images, in that order. A question contains 3 to 17 images. Taxonomic labels follow the original metadata fields: phylum, class, order, family, subfamily, genus, and species. Missing fields are recorded as \texttt{not available}. The correct option is supplied only as training supervision and is not included in the model input.

The model is built on Qwen3.5-4B~\cite{qwen35_4b} with rank-8 LoRA adapters ($\alpha=16$) and a residual pointer head ($d_p=256$), and is fine-tuned offline on these comparison questions. Training uses a global batch size of 64, a learning rate of $2\times10^{-4}$, and a one-cycle learning-rate schedule for 957 parameter updates. To verify the checkpoint ranking, we evaluate Jev on 897 matching questions, one per specimen from the official BIOSCAN-5M \texttt{test} and \texttt{test\_unseen} splits. Each question presents two candidate species, one of which is the true species. Jev chooses candidate A, candidate B, or ``neither matches.'' Checkpoints are ranked by the proportion of correct predictions.

At deployment, we use the frozen CLIBD image encoder to prepare reference evidence for Jev. References for self-improvement queries are drawn from the training reference library $\mathcal R_{\rm tr}$, while those for test queries are drawn from the test reference library $\mathcal R_{\rm te}$. For each query image, we compute cosine similarities to reference images and rank species by their maximum reference-image similarity. We retain the two top-ranked candidate species and select up to eight highest-similarity reference images per candidate. The query image, candidate taxonomic labels, and reference images are then passed to the frozen Jev model to obtain logits for candidate A, candidate B, and ``neither matches,'' together with pointer representations. These outputs are precomputed and stored for tools and the agent to access during inference.

The template below illustrates the interleaved text and image input. The query image appears once, followed by the taxonomic labels and one to eight reference images for candidate A, then those for candidate B. In the actual input, each image receives a unique sequential index in its order of appearance, so different reference images use distinct markers. The semantic placeholders below illustrate only the input order; $n_A,n_B\in\{1,\ldots,8\}$ denote the numbers of reference images for the two candidates.

\Needspace{3\baselineskip}
\begin{lstlisting}[basicstyle=\ttfamily\scriptsize,columns=fullflexible,keepspaces=true,breaklines=true,breakatwhitespace=false,backgroundcolor=\color{manuscriptblue!3!white},frame=single,rulecolor=\color{manuscriptblue!45!black},framerule=0.4pt,framesep=4pt,xleftmargin=4pt,xrightmargin=4pt,aboveskip=6pt,belowskip=6pt,showstringspaces=false]
State:
Query: Compare this query image with the candidate reference images below. Choose A or B if its species matches, or unknown if neither candidate species matches.
<query_image>

Candidate A taxonomy (original source):
Phylum: <A_phylum>
Class: <A_class>
Order: <A_order>
Family: <A_family>
Subfamily: <A_subfamily>
Genus: <A_genus>
Species: <A_species>
Reference images for candidate A:
<A_reference_image_1>
...
<A_reference_image_nA>

Candidate B taxonomy (original source):
Phylum: <B_phylum>
Class: <B_class>
Order: <B_order>
Family: <B_family>
Subfamily: <B_subfamily>
Genus: <B_genus>
Species: <B_species>
Reference images for candidate B:
<B_reference_image_1>
...
<B_reference_image_nB>

Question:
Compare the query image with the reference images. Choose A, B, or unknown if neither candidate species matches.

Choices:
A: The query belongs to candidate species A.
B: The query belongs to candidate species B.
unknown: The query belongs to neither candidate species.
\end{lstlisting}

\subsection{Initial Task Skill}
\label{sec:initial-skill}

This section presents the task skill used by the initial taxonomic harness. It specifies how to retrieve candidates, inspect reference images and DNA, compare candidates using their taxonomic labels, and determine the stopping rank of the predicted path. Retrieval rankings guide candidate selection, while the final decision relies on further comparison of reference evidence.

\Needspace{3\baselineskip}
\begin{lstlisting}[basicstyle=\ttfamily\footnotesize,columns=fullflexible,keepspaces=true,breaklines=true,breakatwhitespace=false,backgroundcolor=\color{manuscriptblue!3!white},frame=single,rulecolor=\color{manuscriptblue!45!black},framerule=0.4pt,framesep=4pt,xleftmargin=4pt,xrightmargin=4pt,aboveskip=6pt,belowskip=6pt,showstringspaces=false]
---
name: biological-taxonomic-assessment
description: Use when performing biological specimen classification and discovery tasks from image and DNA inputs.
---

# Biological Taxonomic Assessment

Given one query specimen with image and DNA inputs, run image and DNA retrieval to identify plausible candidates. Use the retrieval results only to guide candidate selection; for classification evidence, compare the query image and DNA with each candidate's reference images and DNA in `species_dir`. Output the specimen's hierarchy down to the deepest rank supported by the resulting image and DNA evidence.

## Reference and Workspace Layout

/reference_library/
  <species_name>/
    images/            # Reference images
      <reference_image>.jpg
    dna.fasta          # Reference DNA

/skills/biological-taxonomic-assessment/
  memory/              # Prior diagnostic lessons (read-only experience)

- **Reference Library**: Each directory in `/reference_library` represents one species; in retrieval results, `species_dir` points to that directory.
- **Taxonomic Memory**: Markdown lessons from previous evolution rounds in `memory/`. Lessons are background guidance and must never override concrete current evidence.

## Tools

### Image Retriever

The image retriever ranks species in `/reference_library` by similarity to the query image.

Run:

`scripts/retrieve_image.py --query <query_image_path>`

Returns `ranked_candidates_path`, which points to a CSV containing all ranked results. Each result contains `rank`, `hierarchy`, `similarity`, and `species_dir`.

### DNA Retriever

The DNA retriever ranks species in `/reference_library` by similarity to the query DNA.

Run:

`scripts/retrieve_dna.py --query <query_dna_path>`

Returns `ranked_candidates_path`, which points to a CSV containing all ranked results. Each result contains `rank`, `hierarchy`, `similarity`, and `species_dir`.

### Visual Comparison and Crop

Compare diagnostic morphological structures (e.g., wing venation, antennae, body proportions, markings) across competing candidate species, distinguishing genuine anatomical traits from variations in pose, lighting, or background.

When diagnostic traits reside in a small or detailed area, call the `crop_image` tool to enlarge the region of interest before concluding visual detail is insufficient:

- Call `crop_image(image=<path>, bbox=[left, top, right, bottom], scale=<factor>)` with normalized coordinates `[0, 1]`.
- Inspect the returned image using `read_file` to evaluate local features.

## Workflow

1. Inspect the query specimen's image and DNA barcode input, and run image retrieval and DNA retrieval.
2. Review the candidate rankings in the returned `ranked_candidates_path` CSV files. Use `rank` and `similarity` only to identify multiple plausible candidate species, not as classification evidence.
3. Consult relevant prior lessons in `memory/` for known diagnostic patterns, arbitration rules, or confusion cases related to the plausible taxa.

4. For plausible candidates, inspect their `species_dir`: compare query images against reference images (calling `crop_image` if local morphological traits need magnification) and compare query DNA against `dna.fasta`.
5. Compare the query specimen with each plausible candidate using the image and DNA evidence gathered from that candidate's `species_dir`, together with its `hierarchy`. Reconcile cross-modal agreement and conflict across live alternatives at the same taxonomic rank, using memory lessons as guidance without letting memory override concrete current observations.
6. Determine the deepest supported rank and return the hierarchy using the required output format.

## Output format

Return only one JSON object with `hierarchy` as its only top-level key. Within `hierarchy`, include all ranks from `kingdom` through the deepest rank supported by the evidence. Include `species` only when the evidence supports one species over the other plausible candidates.

Example structure:

{
  "hierarchy": {
    "kingdom": "<kingdom>",
    "phylum": "<phylum>",
    "class": "<class>",
    "order": "<order>",
    "family": "<family>",
    "genus": "<genus>"
  }
}
\end{lstlisting}

\subsection{Self-Improvement Skill}
\label{sec:evolution-skill}

This section presents the skill used to guide taxonomic harness self-improvement. It directs the model to analyze reasoning traces and identification and discovery results from historical versions, diagnose limitations, and formulate an improvement direction before selecting a parent and revising its taxonomic harness. After candidate submission, the reasoning traces and metrics produced by execution and evaluation inform the next round of analysis.

\begin{lstlisting}[basicstyle=\ttfamily\footnotesize,columns=fullflexible,keepspaces=true,breaklines=true,breakatwhitespace=false,backgroundcolor=\color{manuscriptblue!3!white},frame=single,rulecolor=\color{manuscriptblue!45!black},framerule=0.4pt,framesep=4pt,xleftmargin=4pt,xrightmargin=4pt,aboveskip=6pt,belowskip=6pt,showstringspaces=false]
---
name: harness-evolve
description: Evolve the taxonomic reasoning harness (tools, workflow, and memory) across Harness Analysis, Harness Evolution, and Harness Evaluation.
---

# Harness Evolver

First read `references/domain-reference.md` for the harness file layout, agent interfaces, evidence paths, and domain constraints.

## Task

Evolve the agent harness--its tools, workflow, and memory--for progressive tri-modal reasoning over specimen images, DNA barcodes, and reference taxonomic text. Given an image, DNA barcode, or paired query alongside the reference evidence database, the task agent predicts a taxonomic path from `kingdom` to a supported stopping rank:
- **Identification**: For species represented in the reference database, predict the full path to `species`, measured by macro-averaged Top-1 species accuracy.
- **Discovery**: For novel species absent from the database, abstain from `species` and stop at the deepest reference-supported higher rank, measured by the Discovery Score over species-level rejection and higher-rank placement accuracy.
- **Objective**: Maximize the Joint Score--the harmonic mean of Identification accuracy and Discovery Score--across image, DNA, and paired queries.

## Workflow

### Stage 1 -- Harness Analysis

- **History & Trace Analysis**: Jointly analyze multiple evaluated harness commits across branches (`git` history and diffs), tri-modal evidence reasoning traces, and identification and discovery evaluation results in `logs/`.
- **Diagnose Limitations**: Identify recurring failures across multimodal Identification and hierarchical Discovery--such as separating closely related species, handling missing or conflicting image and DNA evidence, avoiding false species assignments on novel taxa, and stopping at the deepest reference-supported rank. Inspect representative traces alongside specimen images, DNA barcodes, and reference evidence to locate limitations in tool capabilities, workflow, or memory contents.
- **Identify Improvement Direction**: Formulate one mechanism-level improvement direction rather than a superficial wording tweak, targeting how tools acquire or compare image and DNA evidence, how the workflow coordinates tri-modal reasoning and taxonomic stopping decisions, or what reusable identification and discovery experience belongs in memory.

### Stage 2 -- Harness Evolution

- **Select Parent**: Guided by the improvement direction, select a promising evaluated parent commit across branches rather than defaulting to the latest commit, and create a new branch from it inside `harness/`.
- **Revise Harness**: Modify the parent harness inside `harness/` into one coherent candidate by refining existing tools or introducing new ones, changing the organization of tool calls and reasoning steps in the task skill workflow, or supplementing, correcting, and reorganizing reusable experience in `harness/memory/`.

### Stage 3 -- Harness Evaluation

- **Submit Candidate**: Stage only the modified files in `harness/`, commit using `references/commit-message-template.md`, and stop.
- **Evaluation**: The system runs the task agent with the committed harness on a development task set, collecting reasoning traces and evaluation results for the next round.
\end{lstlisting}

\subsection{Harness Development and Modality Controls}
\label{sec:mechanisms}
\label{sec:controls}

\paragraph{Model and data access.}
\method and its initial variant use the frozen DeepSeek-V4.1-Flash model for task execution, and the same model performs taxonomic harness self-improvement. During self-improvement, evolved harness versions incorporate outputs from the frozen Jev decision tool described in \cref{sec:tool-details} for queries with an image. During self-improvement, the model can access the training reference library $\mathcal R_{\rm tr}$, all 4,000 training queries with their ground-truth paths, and their precomputed Jev outputs to analyze errors and fit tool parameters. Test queries and baseline validation data are not used for self-improvement or final harness selection.

\begin{algorithm}[htbp]
\caption{Taxonomic Harness Self-Improvement}
\label{alg:harness-evolution}
\small
\begin{algorithmic}[1]
\iflatexml\makeatletter{\let\ALC@lno\algorithmicrequire\REQUIRE}\makeatother\else\REQUIRE\fi Frozen multimodal model, initial taxonomic harness $h_0$, evolution queries with ground-truth paths, taxonomic reference library $\mathcal{R}$, number of iterations $B$
\iflatexml\makeatletter{\let\ALC@lno\algorithmicensure\ENSURE}\makeatother\else\ENSURE\fi Final taxonomic harness $h^\ast$
\STATE Execute $h_0$ on the evolution queries, record its reasoning traces $\tau_0$, and compute its scores $\mathbf{m}_0$.
\STATE Initialize $v_0=(h_0,\tau_0,\mathbf{m}_0)$ and $\mathcal{G}_0=(\{v_0\},\varnothing)$.
\FOR{$r=0,\ldots,B-1$}
\STATE \textbf{Taxonomic Harness Analysis:} Inspect the scores and reasoning traces in $\mathcal{G}_r$, diagnose recurring taxonomic errors, and formulate an improvement direction $d_r$.
\STATE \textbf{Taxonomic Harness Evolution:} Select a parent $v_p\in\mathcal{V}_r$ and revise the tools or skills of $h_p$ into a candidate $h'$.
\STATE \textbf{Taxonomic Harness Evaluation:} Execute $h'$ on the same evolution queries, record $\tau'$, and compute $\mathbf{m}'$.
\STATE Add $v'=(h',\tau',\mathbf{m}')$ and the edge $(v_p,v')$ to obtain $\mathcal{G}_{r+1}$.
\ENDFOR
\STATE \textbf{return} the harness $h^\ast$ with the highest joint score $J$ among all nodes of $\mathcal{G}_B$.
\end{algorithmic}
\end{algorithm}

\paragraph{Evolution query sampling and final selection.}
To control evaluation cost, we sample 99 specimens without replacement from each of the identification and discovery training pools using the fixed random seed 20261110. Before sampling, specimens are sorted by their identifiers. The identification pool is processed before the discovery pool, using the same random-number generator throughout. Within each task, the 99 sampled specimens are divided in sampling order into image, DNA, and paired queries, with 33 specimens per configuration; the combined query order is then randomly shuffled. The resulting evolution set contains 198 distinct specimens, each assigned to exactly one query modality, with balanced tasks and modalities.

All candidate versions are evaluated on these same 198 queries, and the joint score $J$ combines identification accuracy and Discovery Score according to the definitions in \cref{sec:metric-details}. Self-improvement runs for eight iterations, following \cref{alg:harness-evolution}. The reasoning traces, evaluation results, and derivation relations of evaluated versions remain in the history graph to guide subsequent revisions. The harness with the highest $J$ is selected and used for image, DNA, and paired queries at test time. Its tools and skills remain fixed during testing.

At iteration $r$, the evolution history graph $\mathcal G_r=(\mathcal V_r,\mathcal E_r)$ contains evaluated harness versions in $\mathcal V_r$ and parent--child derivation relations in $\mathcal E_r$.

\paragraph{Failure handling and fallback.}
All test queries remain in the evaluation denominators. If no valid final taxonomic path is obtained, the query receives no credit for identification accuracy, Discovery Abstention, Exact Hierarchy Accuracy, or HPA at eligible ranks.

The evaluation configuration does not enable task retries after moderation failures or recursion-limit errors. The runtime allows up to three application-level retries for designated transient API errors.

Taxonomic harness self-improvement yields a fusion-path fallback mechanism. If model execution or output parsing fails and a usable fused taxonomic path has already been computed from the current query and reference evidence, the harness returns that path and records the original error and fallback event. If no usable fused path is available, the query remains a failure. Fallback paths are evaluated using the same scoring rules as other predictions.

\paragraph{Reference-evidence modality ablations (RQ3).}
We use the same evolved harness and retain paired image--DNA queries in all configurations. For I+T and D+T, we respectively remove DNA or image reference resources and disable the corresponding retriever. The fusion tool also switches to the image-only or DNA-only input mode matching the retained reference modality, rather than using the full paired fusion inputs. The model can still inspect both raw query inputs, but fusion computation uses only the retained modality's query features and reference resources. The harness code, prompts, and fitted parameters remain fixed.

\paragraph{Ablation of progressive tri-modal evidence reasoning (RQ4).}
Starting from an initial harness with the image and DNA retrieval tools removed, we independently run eight rounds of self-improvement. Raw images, DNA sequences, and taxonomic text remain accessible. The removed tool capabilities include feature encoding, image and DNA vector retrieval, Jev-based decisions, and fusion. The ablation uses the same 198 evolution queries, and the resulting R1 harness is used to evaluate the 1,500 paired test queries.

\subsection{Exploring Cross-Modal Conflict}
\label{sec:ambiguity}

\begin{table}[tbp]
\centering
\caption{\textbf{Rank-gap selection statistics.} Gap is image rank minus DNA rank of the true species.}
\label{tab:hard-gaps}
\footnotesize\setlength{\tabcolsep}{4pt}
\begin{tabular*}{\columnwidth}{@{\extracolsep{\fill}}lrrrrr@{}}
\toprule
\textbf{Set} & \textbf{Queries} & \textbf{Min.} & \textbf{Median} & \textbf{Mean} & \textbf{Max.}\\
\midrule
SDDV & 200 & 355 & 907.5 & 1,447.02 & 9,712\\
SVDD & 200 & $-6{,}169$ & $-3$ & $-233.36$ & $-1$\\
\bottomrule
\end{tabular*}
\end{table}

\begin{table}[tbp]
\centering
\caption{\textbf{Exploring cross-modal conflict.} Species-level macro-averaged Top-1 accuracy (\%, $\uparrow$) on SDDV and SVDD, constructed from image--DNA retrieval-rank differences. Bold/underline mark the best/second-best values per column. I/D/T denote image/\mbox{DNA}/taxonomic text, and I+D denotes paired queries. \textit{w/o Evo.} denotes the initial taxonomic harness. $^{\dagger}$Zero-shot uses frozen DeepSeek-V4.1-Flash with the same hierarchical taxonomic identification and discovery task requirements and JSON output format as \method, without explicitly loading the classification skill.}
\label{tab:ambiguity}
\footnotesize\setlength{\tabcolsep}{2pt}
\begin{tabular*}{\columnwidth}{@{}l@{\extracolsep{\fill}}cccc@{}}
\toprule
\textbf{Method} & \textbf{Query} & \textbf{Evidence} & \textbf{SDDV} & \textbf{SVDD}\\
\midrule
Zero-shot$^{\dagger}$~\cite{deepseek2026v41flash} & I & - & 0.00 & 1.48\\
\method{} w/o Evo. (Ours) & I & I+D+T & 0.00 & 39.17\\
\method{} (Ours) & I & I+D+T & 0.00 & 38.42\\
\midrule
Zero-shot$^{\dagger}$~\cite{deepseek2026v41flash} & D & - & 0.00 & 0.00\\
\method{} w/o Evo. (Ours) & D & I+D+T & \textbf{97.44} & 41.09\\
\method{} (Ours) & D & I+D+T & 96.97 & 50.59\\
\midrule
Zero-shot$^{\dagger}$~\cite{deepseek2026v41flash} & I+D & - & 0.00 & 0.74\\
\method{} w/o Evo. (Ours) & I+D & I+D+T & 91.57 & \textbf{58.77}\\
\method{} (Ours) & I+D & I+D+T & \underline{97.16} & \underline{50.84}\\
\bottomrule
\end{tabular*}
\end{table}

\paragraph{Construction and evaluation setup.}
\label{sec:hard-construction}
To explore how \method behaves when modalities provide inconsistent support, we construct two test subsets, SDDV and SVDD. Differences in the true species' image and DNA retrieval ranks serve as a proxy for two types of cross-modal conflict. This experiment examines responses to different directions of modality support and does not cover every form of cross-modal conflict.

The candidate pool comprises 37,085 seen-species identification test candidates and all 7,887 specimens from the official \texttt{test\_unseen} split, totaling 44,972 specimens and 4,177 species. Using the frozen CLIBD encoders described in \cref{sec:tool-details}, we compute the true species' rank separately for image and DNA retrieval. A species receives the maximum similarity among its reference specimens. We define the gap as image rank minus DNA rank and select the 200 largest gaps for SDDV and the 200 smallest gaps for SVDD, with random tie-breaking at the specimen level. SDDV thus emphasizes cases where DNA retrieval provides stronger support for the true species, whereas SVDD emphasizes stronger image-retrieval support.

SDDV contains 183 seen-species and 17 unseen-species queries, covering 79 families, 161 genera, and 176 species. SVDD contains 148 seen-species and 52 unseen-species queries, covering 50 families, 98 genera, and 135 species. All query species are represented in the test reference library $\mathcal R_{\rm te}$, and query DNA-barcode groups are isolated from the references. Since both subsets are selected from the full candidate pool, they may contain specimens from the standard test sets and share taxa or DNA-barcode groups. \Cref{tab:hard-gaps} summarizes the rank-gap distributions.

We compare Zero-shot, the initial \method, and the evolved \method under image, DNA, and paired queries, reporting species-level macro-averaged Top-1 accuracy. Both the initial and evolved harnesses have access to full tri-modal reference evidence; Zero-shot receives no reference evidence.

\begin{table*}[tp]
\centering
\caption{\textbf{Resource usage of taxonomic harness self-improvement.} Recorded input/output tokens for Analysis \& Evolution and Evaluation, in millions (M). Total Model Calls and Total Tool Calls aggregate both stages. Each round evaluates the candidate harness on the same 198 queries.}
\label{tab:self-improvement-cost}
\small\setlength{\tabcolsep}{3pt}
\begin{tabular*}{\textwidth}{@{}c@{\extracolsep{\fill}}rrrrrr@{}}
\toprule
\multirow{2}{*}{\textbf{Round}} & \multicolumn{2}{c}{\textbf{Analysis \& Evolution}} & \multicolumn{2}{c}{\textbf{Evaluation}} & \multirow{2}{*}{\textbf{Total Model Calls}} & \multirow{2}{*}{\textbf{Total Tool Calls}}\\
\cmidrule(lr){2-3}\cmidrule(lr){4-5}
 & \textbf{Input Tokens (M)} & \textbf{Output Tokens (M)} & \textbf{Input Tokens (M)} & \textbf{Output Tokens (M)} & & \\
\midrule
1 & 40.084 & 0.282 & 16.613 & 0.437 & 1,863 & 2,672\\
2 & 18.277 & 0.113 & 11.511 & 0.272 & 1,533 & 2,117\\
3 & 16.784 & 0.131 & 14.684 & 0.341 & 1,695 & 2,413\\
4 & 25.732 & 0.173 & 12.595 & 0.325 & 1,499 & 2,098\\
5 & 23.948 & 0.172 & 14.491 & 0.371 & 1,683 & 2,400\\
6 & 33.476 & 0.224 & 12.361 & 0.281 & 1,493 & 2,043\\
7 & 49.555 & 0.253 & 12.231 & 0.271 & 1,533 & 2,050\\
8 & 44.191 & 0.189 & 9.541 & 0.223 & 1,269 & 1,642\\
\midrule
\textbf{Total} & \textbf{252.048} & \textbf{1.536} & \textbf{104.026} & \textbf{2.522} & \textbf{12,568} & \textbf{17,435}\\
\bottomrule
\end{tabular*}
\end{table*}

\paragraph{Results and analysis.}
Performance differs substantially across query inputs. With DNA queries, the evolved \method reaches 96.97\% on SDDV and 50.59\% on SVDD; with paired queries, it reaches 97.16\% and 50.84\%, respectively (\cref{tab:ambiguity}). Image queries, by contrast, obtain 0.00\% on SDDV and 38.42\% on SVDD. These results suggest that, even with the same reference evidence modalities available, performance under cross-modal disagreement may depend on the query modality. Zero-shot remains at or below 1.48\% on both subsets, indicating the difficulty of these cases without reference evidence.

Self-improvement does not yield uniform gains across conditions. Paired-query accuracy on SDDV increases by 5.59 percentage points, and DNA-query accuracy on SVDD increases by 9.50 points. However, paired-query accuracy on SVDD decreases from 58.77\% to 50.84\%. Optimizing joint identification and discovery performance on mixed training queries therefore does not guarantee improvements for every type of cross-modal conflict. This exploratory result motivates further investigation into handling both types of cross-modal disagreement during self-improvement.

\subsection{Cost of Taxonomic Harness Self-Improvement}
\label{sec:efficiency}

\paragraph{Scope and measurements.}
We measure the recorded resource usage of the eight self-improvement rounds described in \cref{sec:mechanisms}, separating two stages. \textit{Analysis \& Evolution} comprises the model's analysis of historical results and reasoning traces, formulation of improvement directions, and revision of candidate harnesses. \textit{Evaluation} executes each candidate harness on the fixed set of 198 evolution queries and computes its evaluation results, yielding 1,584 query evaluations across eight rounds. The measurements cover only Analysis \& Evolution and candidate Evaluation within these eight self-improvement rounds.

Input Tokens and Output Tokens are the recorded input and output token totals for model calls in each stage. Inputs accumulate the full context submitted on each call; historical content supplied again in later calls is counted again. The Total Model Calls column reports recorded model interactions across both stages, without counting multiple streaming records of the same interaction separately. The Total Tool Calls column reports model-initiated tool invocations: reading and editing files and executing programs during Analysis \& Evolution, and retrieval, reference inspection, image cropping, and other tool operations during Evaluation. It therefore includes more than image and DNA retrieval alone. Recorded failed interactions contribute to call counts; missing token usage is not estimated. \Cref{tab:self-improvement-cost} reports the per-round measurements.

\paragraph{Results and analysis.}
On the same 198 evolution queries, the combined input and output tokens for candidate evaluation decrease by 42.73\% from the first to the eighth round, while evaluation tool calls decrease from 2,463 to 1,424 (42.18\%). Average token usage per query evaluation falls from approximately 86,110 to 49,313. Thus, the later harness executes tasks on this fixed query set with less cumulative model context and fewer tool calls.

\subsection{Discovery Stopping and Placement Analysis}
\label{sec:discovery-stopping-analysis}

We compare saved predictions from the initial and evolved taxonomic harnesses on the same 500 discovery test queries with paired image and DNA inputs. No model is rerun. For each query, we use both its reference-supported target path and its original full taxonomic lineage. The latter distinguishes a correct extension beyond the supported rank from an incorrect lower-rank assignment.

\paragraph{Mutually exclusive categories.}
We first classify queries that yield no valid taxonomic path as \textit{invalid output}. A valid path must be parseable into the prescribed structure, contain nonempty labels at consecutive ranks starting from kingdom, and match the taxonomic lineage of at least one species in the reference library. Among valid outputs, any nonempty species assignment is classified as \textit{wrong species assignment}, regardless of its higher-rank labels, because discovery species are absent from the reference library. The remaining outputs omit species and are assigned to one of four categories: (i) \textit{exact target match}, with all labels and the stopping rank equal to the target; (ii) \textit{conservative stop}, a strict prefix of the target; (iii) \textit{overdeep on correct path}, extending beyond the reference-supported rank while matching the query's original lineage through the predicted stopping rank; or (iv) \textit{wrong branch}, containing an incorrect label relative to that lineage. A correct supported prefix followed by an incorrect lower-rank label belongs to the last category, rather than to a correct-path extension. These rules exhaust the saved predictions without overlap. Percentages in \cref{tab:discovery-stopping-analysis} use all 500 discovery queries as the denominator.

\begin{table}[tbp]
\centering
\caption{\textbf{Discovery stopping and placement.} Counts (percentages) on the same 500 paired-input discovery queries. Initial and Evolved denote the taxonomic harness before and after self-improvement, respectively. Categories are mutually exclusive.}
\label{tab:discovery-stopping-analysis}
\footnotesize\setlength{\tabcolsep}{3pt}
\begin{tabular*}{\columnwidth}{@{}l@{\extracolsep{\fill}}cc@{}}
\toprule
\textbf{Category} & \textbf{Initial} & \textbf{Evolved}\\
\midrule
Exact target match & 201 (40.20\%) & 314 (62.80\%)\\
Conservative stop & 52 (10.40\%) & 0 (0.00\%)\\
Overdeep on correct path & 0 (0.00\%) & 0 (0.00\%)\\
Wrong branch & 80 (16.00\%) & 182 (36.40\%)\\
Wrong species assignment & 106 (21.20\%) & 4 (0.80\%)\\
Invalid output & 61 (12.20\%) & 0 (0.00\%)\\
\midrule
Total & 500 (100.00\%) & 500 (100.00\%)\\
\bottomrule
\end{tabular*}
\end{table}

\vspace{-\baselineskip}
\paragraph{Results and analysis.}
Conservative stopping accounts for only 52 of the 299 non-exact initial predictions (17.39\%); wrong species assignments and invalid outputs together account for 167 (55.85\%). After self-improvement, 182 of the 186 remaining non-exact predictions (97.85\%) enter a wrong branch, while none stop conservatively. Exact matches increase from 201 to 314, and wrong species assignments and invalid outputs decrease from 106 to 4 and from 61 to 0, respectively. However, wrong-branch predictions increase from 80 to 182, so the gains do not imply a uniform reduction in placement errors. Of the 182 evolved wrong-branch predictions, 88 preserve the complete supported target prefix but continue into an incorrect lower-rank branch; the other 94 diverge within the supported prefix. Remaining non-exact predictions therefore mainly reflect wrong placement or unsupported continuation, rather than conservative stopping.

\end{document}